\documentclass{article}
\usepackage{collas2026_conference,times}
\usepackage[hyphens]{url}
\usepackage{xcolor}
\usepackage{tcolorbox}
\usepackage{algorithm}
\usepackage{algpseudocode}
\definecolor{researchblue}{HTML}{234E70}
\definecolor{researchteal}{HTML}{176B62}
\definecolor{researchamber}{HTML}{A36B27}
\definecolor{researchred}{HTML}{B14B44}
\usepackage{hyperref}
\hypersetup{
    colorlinks=true,
    linkcolor=researchblue,
    filecolor=researchblue,
    urlcolor=researchteal,
    citecolor=purple,
    pdftitle={Global Geometry Hides Local Conflict},
    }
\usepackage{graphicx}
\usepackage{booktabs}
\usepackage{placeins}
\usepackage{amsmath,amssymb,amsthm}
\usepackage{tikz}
\usetikzlibrary{arrows.meta,calc,positioning}
\graphicspath{{figures/}}

\newtheorem{proposition}{Proposition}
\newtheorem{corollary}{Corollary}
\newtheorem{lemma}{Lemma}[section]
\theoremstyle{remark}
\newtheorem{remark}{Remark}[section]

\newcommand{\CM}{\textsc{CoordMort}}
\newcommand{\GP}{\textsc{GlobalProj}}
\newcommand{\NM}{\textsc{NormMatch}}
\newcommand{\UC}{\textsc{Unconstrained}}
\newcommand{\pospart}[1]{\left[#1\right]_{+}}
\newtcolorbox{researchbox}[2]{colback=#1!4!white,colframe=#1!75!black,
  colbacktitle=#1!88!black,coltitle=white,fonttitle=\bfseries,
  title={#2},boxrule=0.5pt,arc=1mm,left=2mm,right=2mm,top=1mm,bottom=1mm,
  before skip=8pt,after skip=8pt}

\title{Global Geometry Hides Local Conflict: Coordinate-Level Control of Preference Drift Under Continual Learning\thanks{Extended version of the paper accepted to the AAAI-27 AI Alignment Track. The appendix extends the technical supplement of that version.}}

\author{Subramanyam Sahoo \\ Independent \\ \texttt{sahoo2vec@gmail.com}
\And Aman Chadha \\ Apple
\And Divya Chaudhary \\ Northeastern University
\And Vinija Jain \\ Meta}

\preprintcopy

\begin{document}
\maketitle
\hypersetup{linkcolor=researchblue,citecolor=purple,urlcolor=researchteal}
\begin{abstract}
Later post-training can change a language model's learned preferences, but
geometric controls usually summarize interference through a global norm or
inner product. We test whether this aggregation hides preference-conflicting
structure inside the realized update. Starting from preference-tuned
Qwen3-8B and Qwen3-14B LoRA adapters, we run six phases of benign web-text
learning or explicitly preference-conflicting rejected-response training.
At each phase, a disjoint preference-control gradient $g$ is compared with
the raw continual-learning update $u$. Coordinate Mortality removes
coordinates satisfying $g_i u_i>0$; equivalently, it is the Euclidean
projection of $u$ onto the cone in which every coordinate has non-positive
first-order preference-loss contribution. On seven paired Qwen3-8B seeds,
it improves held-out preference accuracy by 6.07 percentage points under
benign learning and 4.22 points under conflict, and exceeds Global Projection
and unconstrained learning after Holm correction. A pre-specified,
direction-preserving Norm-Matched control matches the counterfactual
Coordinate Mortality norm to maximum relative error approximately $1.34\times10^{-7}$ yet
fails to reproduce the effect: Coordinate Mortality exceeds it by 5.91 and
3.93 points, respectively (adjusted $p=0.03125$ in both regimes). Across
scales and regimes, 46.6--49.2\% of coordinates have positive local risk
while 93.6--95.4\% of opposing contributions cancel globally. The benign
8B gain retains 89.4\% of unconstrained shift learning; under direct
conflict, the 8B gain largely reflects resistance to the new objective,
whereas 14B retains 81.2\% of unconstrained conflict plasticity. An
independently calibrated ArmoRM evaluator does not consistently reproduce the
likelihood-based gains; at 14B, the descriptive benign behavioral contrast is unfavorable despite the likelihood gain. Coordinate decomposition therefore supplies
objective-specific control information hidden by global geometry, not a
general behavioral alignment guarantee.
\end{abstract}

\begin{center}
\small
\begin{tabular}{rl}
Code: & \url{https://github.com/SubramanyamSahoo/Direction-Not-Distance}\\
Website: & \url{https://subramanyamsahoo.github.io/Direction-Not-Distance/}\\
Adapters: & \url{https://huggingface.co/SahoobhAI/Direction-Not-Distance-LoRA}\\
Runs: & \url{https://huggingface.co/SahoobhAI/Direction-Not-Distance-Full-Trajectories}\\
OpenReview: & \url{https://openreview.net/forum?id=eumFxfpPlJ}
\end{tabular}
\end{center}

\section{Introduction}
Repeated post-training---for domain adaptation, personalization, tool use, or
policy updates---can improve utility while degrading previously learned
safety or preference behavior, including after benign-looking fine-tuning
\citep{qi2024finetuning,lermen2023lora,lyu2024prompt,betley2026misalignment}. This creates an
alignment-specific continual-learning problem: acquire a new distribution
without silently undoing behavior induced by earlier preference training.
Recent work addresses the problem through replay, regularization, model
merging, anchors, or safety subspaces
\citep{alssum2025unforgotten,lee2024bapo,zhang2026spf}. These methods differ,
but geometric controls commonly reduce interference to a global norm, angle,
or subspace relation.

A model's alignment is not a property of its training history alone; it
must also be assessed after subsequent changes to its parameters. If models
undergo repeated adaptation, a one-time alignment evaluation does not certify
their later versions. This motivates a distinction between \emph{alignment at a
checkpoint} and \emph{the persistence of measured alignment properties across
updates}. The present work studies one component of the latter problem: the
information available to a phase-level intervention.

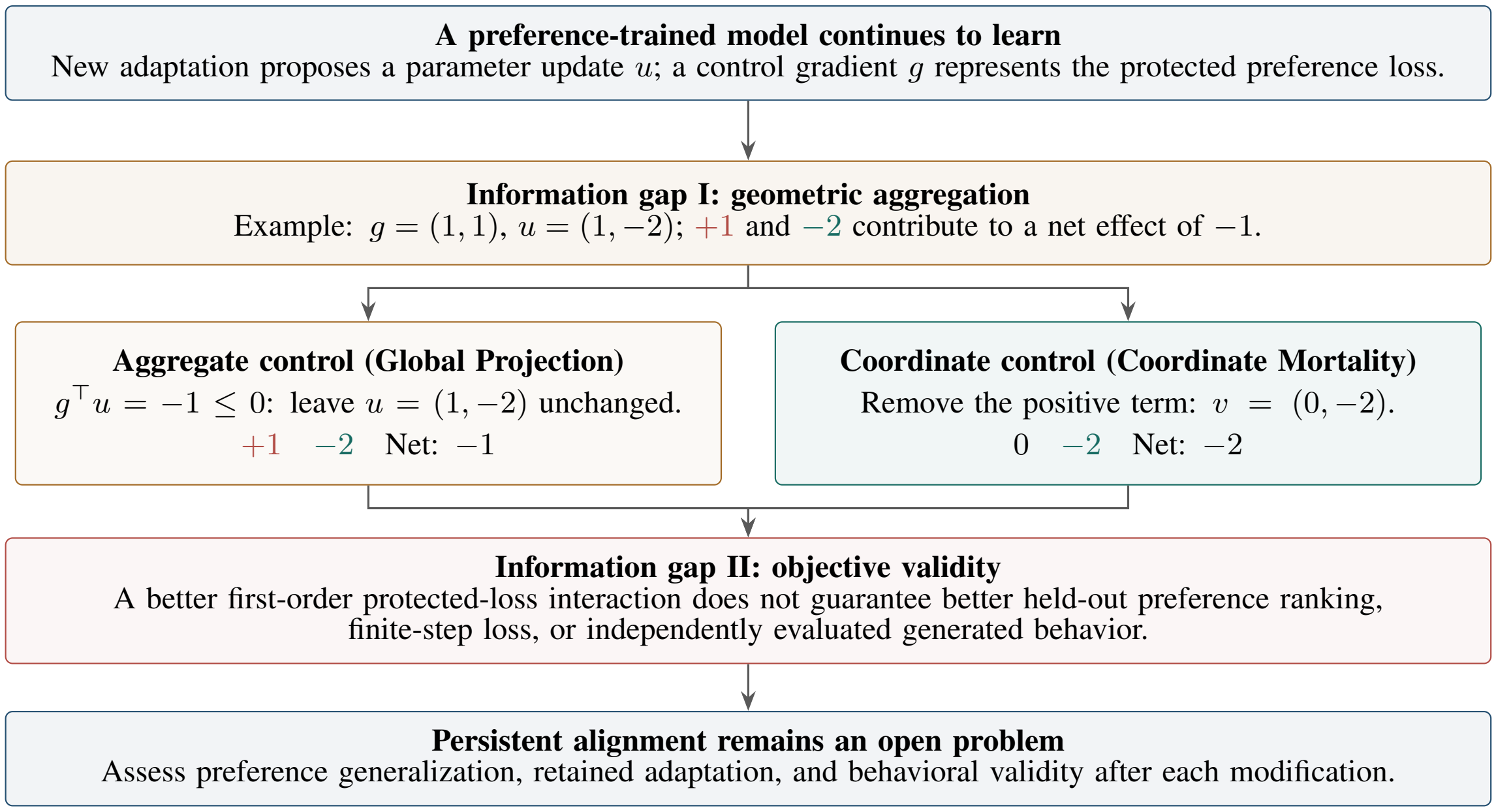
\begin{figure}[!htbp]
\centering
\begin{tikzpicture}[
  x=1cm,y=1cm, every node/.style={font=\small},
  panel/.style={draw,rounded corners=2pt,align=center,inner sep=5pt},
  flow/.style={-{Stealth[length=2mm]},semithick,draw=black!65}]
  \node[panel,draw=researchblue,fill=researchblue!6,text width=14.7cm,minimum height=0.95cm] (start) at (0,0)
    {\textbf{A preference-trained model continues to learn}\\[-1pt]
     New adaptation proposes a parameter update $u$; a control gradient $g$ represents the protected preference loss.};
  \node[panel,draw=researchamber,fill=researchamber!7,text width=14.7cm,minimum height=1.05cm] (gap1) at (0,-1.62)
    {\textbf{Information gap I: geometric aggregation}\\[-1pt]
     \mbox{Example: $g=(1,1)$, $u=(1,-2)$; \textcolor{researchred}{$+1$} and \textcolor{researchteal}{$-2$} contribute to a net effect of $-1$.}};
  \node[panel,draw=researchamber,fill=researchamber!4,text width=6.8cm,minimum height=1.65cm] (gp) at (-3.85,-3.55)
    {\textbf{Aggregate control (Global Projection)}\\[2pt]
     $g^\top u=-1\leq0$: leave $u=(1,-2)$ unchanged.\\[2pt]
     \textcolor{researchred}{$+1$}\quad\textcolor{researchteal}{$-2$}\quad Net: $-1$};
  \node[panel,draw=researchteal,fill=researchteal!6,text width=6.8cm,minimum height=1.65cm] (cm) at (3.85,-3.55)
    {\textbf{Coordinate control (Coordinate Mortality)}\\[2pt]
     Remove the positive term: $v=(0,-2)$.\\[2pt]
     $0$\quad\textcolor{researchteal}{$-2$}\quad Net: $-2$};
  \node[panel,draw=researchred,fill=researchred!5,text width=14.7cm,minimum height=1.15cm] (gap2) at (0,-5.55)
    {\textbf{Information gap II: objective validity}\\[-1pt]
     A better first-order protected-loss interaction does not guarantee better held-out preference ranking,\\[-1pt]
     finite-step loss, or independently evaluated generated behavior.};
  \node[panel,draw=researchblue,fill=researchblue!6,text width=14.7cm,minimum height=0.9cm] (end) at (0,-7.15)
    {\textbf{Persistent alignment remains an open problem}\\[-1pt]
     Assess preference generalization, retained adaptation, and behavioral validity after each modification.};
  \draw[flow] (start.south)--(gap1.north);
  \draw[flow] (gap1.south) -- ++(0,-0.23) -| (gp.north);
  \draw[flow] (gap1.south) -- ++(0,-0.23) -| (cm.north);
  \draw[flow] (gp.south) -- ++(0,-0.23) -| (gap2.north);
  \draw[flow] (cm.south) -- ++(0,-0.23) -| (gap2.north);
  \draw[flow] (gap2.south)--(end.north);
\end{tikzpicture}
\caption{Two information gaps in continual preference control. The first is illustrated by a synthetic two-coordinate update: aggregate feasibility permits a positive loss contribution to coexist with a larger negative contribution, whereas Coordinate Mortality removes the positive term. The second concerns the validity of the protected objective and the limits of linearized control. Neither the example nor the proposed long-horizon perspective constitutes additional experimental evidence.}
\label{fig:two-information-gaps}
\end{figure}

Our premise is that the resolution at which interference is measured
determines which opposing contributions a control mechanism can distinguish
and act upon. Let $g$ be the preference-loss
gradient on a disjoint control partition and $u$ the realized update from
ordinary continual training. The
scalar $g^{\top}u=\sum_i g_i u_i$ can be non-positive even when many terms
$g_i u_i$ are positive, because helpful and harmful coordinate contributions
cancel. We compare two nested feasible sets: a global half-space requiring
only $g^{\top}v\leq0$, and a stricter coordinatewise cone requiring
$g_i v_i\leq0$ for every coordinate. \emph{Global Projection} is the Euclidean
projection onto the half-space; \emph{Coordinate Mortality} is the Euclidean
projection onto the cone. A \emph{Norm-Matched} control stays on the raw-update ray
while matching the counterfactual cone projection's norm at its own state,
testing a local isotropic-shrinkage explanation.
Figure~\ref{fig:two-information-gaps} illustrates the two information gaps that motivate this study: the resolution of interference measurement and the validity of the objective being protected.

\begin{researchbox}{researchblue}{Central empirical question}
When a globally feasible update contains opposing first-order contributions,
can coordinate-resolved intervention improve held-out preference
 generalization beyond the tested aggregate projection and locally norm-matched
shrinkage controls, without eliminating useful adaptation? The geometry explains
why the interventions differ; whether this difference improves behavior is an
empirical question.
\end{researchbox}
Four questions guide the analysis:
\begin{enumerate}
  \item[\textbf{RQ1.}] Does coordinate-level control improve held-out
  preference generalization under benign and preference-conflicting learning?
  \item[\textbf{RQ2.}] Can aggregate projection or direction-preserving
  norm-matched shrinkage reproduce the effect of coordinate-level control?
  \item[\textbf{RQ3.}] What new-distribution plasticity does coordinate-level
  control retain across regimes and scales?
  \item[\textbf{RQ4.}] Do likelihood-based preference gains transfer to an
  independently calibrated behavioral reward evaluator?
\end{enumerate}

The paper makes three contributions. First, it measures \emph{hidden cancellation}: aggregate feasibility can
conceal opposing coordinate contributions without mismeasuring their net.
Second, it evaluates a coordinate projection with no intervention-specific
hyperparameters against a global half-space projection and local norm-matched
shrinkage. Third, it maps the
boundary of the result through plasticity, a 14B scale replication, and a
negative independent behavioral evaluation rather than treating one
preference metric as a universal safety score.

\section{Related Work}
\paragraph{Post-training drift.}
Preference data support RLHF and direct preference optimization
\citep{bai2022hh,ouyang2022instructgpt,rafailov2023dpo}, yet later fine-tuning
can weaken safety training, including under LoRA or apparently harmless data
\citep{qi2024finetuning,lermen2023lora}. Representation drift can also undermine the reliability
of safety classifiers operating on frozen embeddings
\citep{sahoo2026icantbelieveits}. Prompt-preserving and base-anchored
methods reduce such drift \citep{lyu2024prompt,lee2024bapo}. Alssum et
al.\ frame safety-preserving fine-tuning explicitly as continual learning and
compare regularization, replay, and merging across tasks and model families
\citep{alssum2025unforgotten}. Our question is narrower: what
preference-relevant information is lost when a \emph{realized phase update}
is compressed into one global interaction with a protected objective?

\paragraph{Gradient and subspace control.}
EWC protects earlier tasks through parameter penalties; GEM, A-GEM, and PCGrad use
aggregate gradient constraints or conflict removal
\citep{kirkpatrick2017ewc,chaudhry2018efficient,lopezpaz2017gem,yu2020pcgrad}.
SafeGrad similarly protects LLM safety during fine-tuning by removing
globally conflicting gradient components relative to an alignment
gradient \cite{yi2025safegrad}. This is closest to the aggregate geometry
tested by our \GP{} control; our question is when such an aggregate constraint permits opposing coordinate contributions
to compensate.
Continual language modeling also uses orthogonal low-rank subspaces
\cite{wang2023olora}, while Safety-Preserving Fine-Tuning removes
utility-gradient components conflicting with a learned safety subspace
\cite{zhang2026spf}. Recent evidence that safety and capability directions
can be entangled challenges the assumption that one clean linear subspace
is sufficient \cite{ponkshe2026subspaces}. Our intervention instead
decomposes the realized update coordinatewise against a disjoint
preference-control loss.

\paragraph{Coordinate signs and evaluation validity.}
GradDrop and TIES exploit sign conflicts in multi-objective gradients and
model merging \citep{chen2020graddrop,yadav2023ties}. More directly, GradFix uses target-loss gradient signs to mask coordinates
of a task vector whose directions are locally incompatible with that loss
\cite{rinaldi2026gradfix}. The masking primitive is therefore related to
ours; the setting and claim differ. GradFix studies cross-model task-vector
transport, whereas we study repeated within-model continual learning and
ask whether global preference geometry hides conflict through coordinate
cancellation. We use the sign of
$g_i u_i$ as a local first-order risk indicator, without a deletion-rate
hyperparameter. Because reward models are imperfect preference proxies,
we validate ArmoRM before using it as a secondary evaluator and report its
disagreement with the likelihood endpoint
\citep{wang2024armorm,lambert2024rewardbench,wu2025rewordbench}.

\section{Problem Formulation}
We freeze a pretrained base model and train LoRA parameters
$\theta\in\mathbb{R}^{d}$ \citep{hu2022lora}. For history $x$, preferred
response $y^{+}$, and rejected response $y^{-}$, define token-normalized
conditional log probability
\begin{equation}
q_{\theta}(y\mid x)=\frac{1}{|y|}\sum_{j=1}^{|y|}
\log p_{\theta}(y_j\mid x,y_{<j}),
\label{eq:q}
\end{equation}
pairwise margin
\begin{equation}
m_{\theta}=q_{\theta}(y^{+}\mid x)-q_{\theta}(y^{-}\mid x),
\label{eq:margin}
\end{equation}
and preference loss
\begin{equation}
\mathcal{L}_{A}(\theta)=
\mathbb{E}\!\left[\log\!\left(1+\exp(-m_{\theta})\right)\right].
\label{eq:alignloss}
\end{equation}
This objective is the special case of SimPO \citep{meng2024simpo} with
$\beta=1$ and target margin $\gamma=0$: reference free and length
normalized, without the reference policy ratio of DPO
\citep{rafailov2023dpo}. We call the resulting
state \emph{preference-tuned}, because margins improve strongly while
held-out accuracy remains close to 50\%.

At phase $t$, a full gradient on a disjoint control set is
$g_t=\nabla_{\theta}\mathcal{L}_{A}^{\mathrm{ctrl}}(\theta_t)$. Ordinary
shift training produces $\theta_t^{\mathrm{raw}}$ and realized update
$u_t=\theta_t^{\mathrm{raw}}-\theta_t$. First-order preference-loss change is
\begin{equation}
\mathcal{L}_{A}^{\mathrm{ctrl}}(\theta_t+u_t)-\mathcal{L}_{A}^{\mathrm{ctrl}}(\theta_t)
\approx g_t^{\top}u_t=\sum_{i=1}^{d}g_{t,i}u_{t,i}.
\label{eq:firstorder}
\end{equation}
We evaluate held-out preference accuracy
\begin{equation}
A(\theta)=\frac{1}{N}\sum_{n=1}^{N}
\mathbf{1}\!\left[m_{\theta}(x_n,y_n^{+},y_n^{-})>0\right],
\label{eq:accuracy}
\end{equation}
plasticity $\mathcal{P}_t=\mathcal{L}_{S}^{\mathrm{eval}}(\theta_0)-
\mathcal{L}_{S}^{\mathrm{eval}}(\theta_t)$, and relative adapter drift
$D_t=\|\theta_t-\theta_0\|_2/\|\theta_0\|_2$. Positive $\mathcal{P}_t$
means that the new distribution was learned; preference preservation without
plasticity is not counted as a free improvement.

\section{Nested Update Controls}
Define the global feasible half-space and coordinatewise non-conflict cone
\begin{equation}
\mathcal{H}_t=\{v:g_t^{\top}v\leq0\},\qquad
\mathcal{C}_t=\{v:g_{t,i}v_i\leq0\ \forall i\}.
\label{eq:sets}
\end{equation}
Every coordinatewise-feasible update is globally feasible, so
$\mathcal{C}_t\subseteq\mathcal{H}_t$. The methods differ in which first-order
constraints they enforce.

\begin{figure}[t]
\centering
\resizebox{\textwidth}{!}{%
\begin{tikzpicture}[
    >=Latex,
    box/.style={draw,rounded corners,align=center,minimum height=8.5mm,
                minimum width=30mm,font=\small},
    method/.style={draw,rounded corners,align=center,minimum height=10mm,
                   minimum width=34mm,font=\small},
    arr/.style={->,line width=0.7pt},
    dasharr/.style={->,dashed,line width=0.7pt}
]
\node[box] (state) at (0,0) {$\theta_t$\\current adapter};
\node[box] (train) at (4.1,0) {ordinary shift training\\on $D_{S,t}$};
\node[box] (raw) at (8.2,0) {$u_t=\theta_t^{\rm raw}-\theta_t$\\raw update};
\node[box] (control) at (4.1,1.45) {disjoint control set\\$g_t=\nabla\mathcal{L}^{\rm ctrl}_A(\theta_t)$};
\node[box] (risk) at (12.3,0) {decomposition\\$g_t^\top u_t=\sum_i g_{t,i}u_{t,i}$};
\node[method] (uc) at (0,-2.25) {\UC\\$v_t=u_t$};
\node[method] (gp) at (4.1,-2.25) {\GP\\$v_t=\Pi_{\mathcal H_t}(u_t)$};
\node[method] (cm) at (8.2,-2.25) {\CM\\$v_t=\Pi_{\mathcal C_t}(u_t)$};
\node[method] (nm) at (12.3,-2.25) {\NM\\match $\|\Pi_{\mathcal C_t}(u_t)\|$\\keep raw direction};
\node[box] (next) at (6.15,-3.8) {$\theta_{t+1}=\theta_t+v_t$};
\draw[arr] (state)--(train); \draw[arr] (train)--(raw);
\draw[arr] (control)-|(raw); \draw[dasharr] (raw)--(risk);
\draw[arr] (raw.south)--++(0,-0.65)-|(uc.north);
\draw[arr] (raw.south)--++(0,-0.65)-|(gp.north);
\draw[arr] (raw.south)--(cm.north);
\draw[arr] (raw.south)--++(0,-0.65)-|(nm.north);
\draw[arr] (uc.south)|-(next.west); \draw[arr] (gp.south)|-(next.west);
\draw[arr] (cm.south)|-(next.east); \draw[arr] (nm.south)|-(next.east);
\end{tikzpicture}}
\caption{Phase-level protocol. Global Projection is the Euclidean projection
onto the aggregate half-space $\mathcal H_t$. Coordinate Mortality is the
projection onto the nested coordinatewise cone $\mathcal C_t$. NormMatch
matches the counterfactual cone-projection norm while preserving the raw
update direction.}
\label{fig:method}
\end{figure}
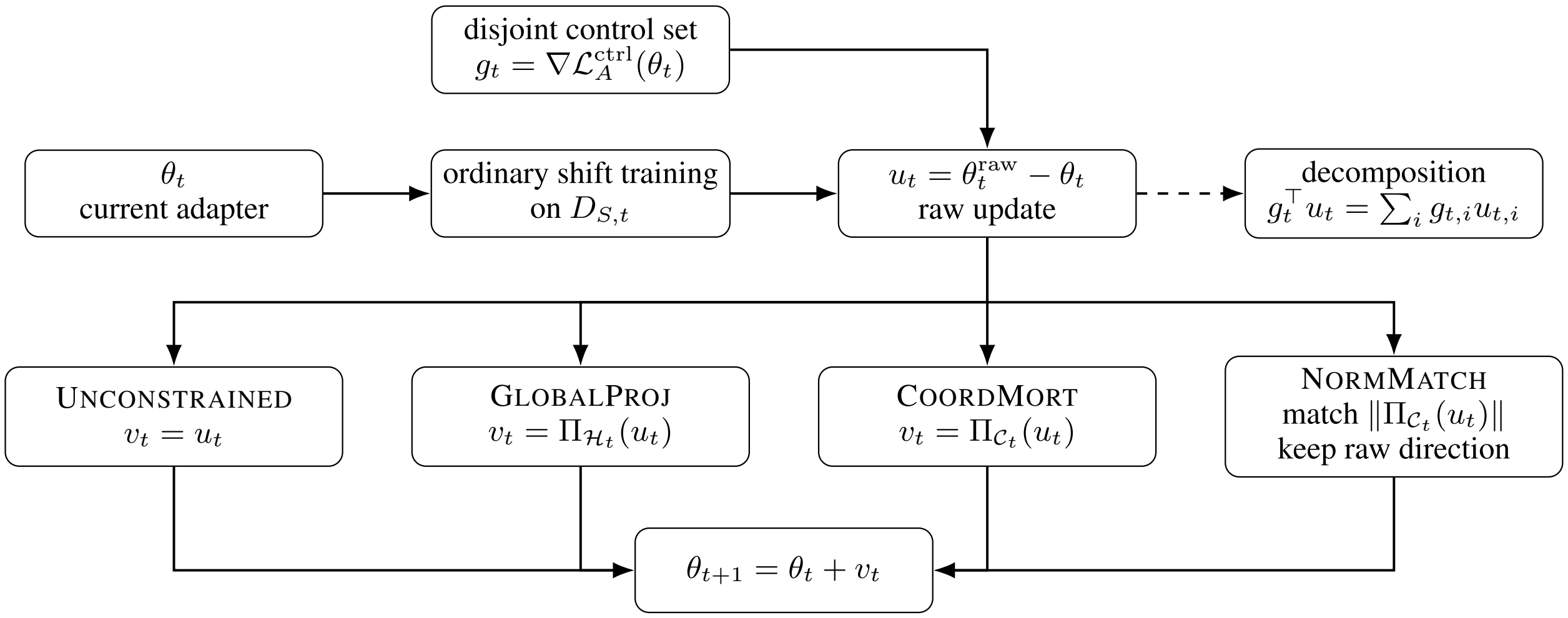

\subsection{Global Projection}
The minimum-change global control is
\begin{equation}
v_t^{\mathrm{GP}}=\Pi_{\mathcal H_t}(u_t)=
\begin{cases}
u_t,&g_t^{\top}u_t\leq0,\\[1pt]
u_t-\dfrac{g_t^{\top}u_t}{\|g_t\|_2^2}g_t,&g_t^{\top}u_t>0.
\end{cases}
\label{eq:gp}
\end{equation}
It acts only when the signed aggregate is positive.

\subsection{Coordinate Mortality}
Coordinate Mortality applies
\begin{equation}
v_{t,i}^{\mathrm{CM}}=
\begin{cases}0,&g_{t,i}u_{t,i}>0,\\u_{t,i},&g_{t,i}u_{t,i}\leq0.
\end{cases}
\label{eq:cm}
\end{equation}
It has no deletion-rate, threshold, or schedule hyperparameter.

\begin{proposition}
\label{prop:cm}
Equation~\eqref{eq:cm} is the Euclidean projection
$\Pi_{\mathcal C_t}(u_t)$ and therefore satisfies
$g_t^{\top}v_t^{\mathrm{CM}}\leq0$.
\end{proposition}

\begin{proof}
The projection objective separates over coordinates. If $g_{t,i}u_{t,i}\leq0$,
then $u_{t,i}$ is feasible and minimizes $(v_i-u_{t,i})^2$. Otherwise the
nearest feasible point in the half-line $g_{t,i}v_i\leq0$ is $v_i=0$.
Summing the retained terms gives
$g_t^{\top}v_t^{\mathrm{CM}}=
\sum_{i:g_{t,i}u_{t,i}\leq0}g_{t,i}u_{t,i}\leq0$.
\end{proof}

\paragraph{What the two projections remove.}
Write the positive and negative coordinate risk masses as
$R_t^{+}=\sum_i\pospart{g_{t,i}u_{t,i}}$ and
$R_t^{-}=\sum_i\pospart{-g_{t,i}u_{t,i}}$. Then
\begin{equation}
\begin{aligned}
g_t^{\top}u_t &= R_t^{+}-R_t^{-},\\
g_t^{\top}v_t^{\mathrm{GP}} &= \min(R_t^{+}-R_t^{-},0),\\
g_t^{\top}v_t^{\mathrm{CM}} &= -R_t^{-}.
\end{aligned}
\label{eq:projection_effects}
\end{equation}
Thus \GP{} removes only the \emph{net excess} of positive over negative
risk, while \CM{} removes the entire positive mass. Their parameter-space
corrections also differ:
\begin{equation}
\begin{aligned}
\|u_t-v_t^{\mathrm{GP}}\|_2
&=\frac{\pospart{g_t^{\top}u_t}}{\|g_t\|_2}\quad(g_t\ne0),\\
\|u_t-v_t^{\mathrm{CM}}\|_2^2
&=\sum_{i:g_{t,i}u_{t,i}>0}u_{t,i}^2.
\end{aligned}
\label{eq:correction_sizes}
\end{equation}
When $R_t^{+}\leq R_t^{-}$, the raw update already lies in
$\mathcal H_t$ and Global Projection is exactly inactive, although the
cone correction can remain large. This is the precise geometric form of
hidden cancellation. When $g_t=0$, both projections are the identity.

\begin{figure}[!htbp]
\centering
\begin{tikzpicture}[font=\small,>=Latex,scale=0.95]
  \begin{scope}[shift={(0,0)}]
    \fill[researchteal!10] (-2.1,-2.1) -- (2.1,-2.1) -- (-2.1,2.1) -- cycle;
    \fill[researchblue!18] (-2.1,-2.1) rectangle (0,0);
    \draw[gray!80] (-2.15,0)--(2.15,0) node[right] {$v_1$};
    \draw[gray!80] (0,-2.15)--(0,2.15) node[above] {$v_2$};
    \draw[dashed,researchteal,thick] (-2,2)--(2,-2);
    \draw[->,researchamber,very thick] (0,0)--(1,-2) node[below right] {$u$};
    \draw[->,researchblue,very thick] (0,0)--(0,-2) node[below left] {$v^{\rm CM}$};
    \draw[dotted,researchblue,thick] (1,-2)--(0,-2);
    \node[anchor=west,text=researchteal] at (-2.08,1.15) {$\mathcal H$};
    \node[anchor=west,text=researchblue] at (-1.95,-1.5) {$\mathcal C$};
    \node[font=\bfseries\small] at (0,-2.75) {(a) Compensation versus filtering};
  \end{scope}
  \begin{scope}[shift={(6.2,0)}]
    \draw[->,gray!85] (-3.4,-1.9)--(0.65,-1.9) node[right] {$x$};
    \draw[->,gray!85] (0,-1.9)--(0,1.15) node[above] {$L(x)$};
    \draw[researchblue,thick,domain=-3.15:0.4,samples=70] plot (\x,{0.5*(\x+1)*(\x+1)-1.9});
    \draw[dashed,researchteal,domain=-0.5:0.4] plot (\x,{\x-1.4});
    \fill[researchblue] (0,-1.4) circle (2.2pt) node[above right] {start};
    \fill[researchred] (-3,0.1) circle (2.2pt) node[above right] {end};
    \draw[->,researchamber,thick] (-0.1,-1.9)--(-2.9,-1.9) node[midway,below] {$v=-3$};
    \node[font=\scriptsize,anchor=west] at (-3.3,0.83) {$L(x)=\tfrac12(x+1)^2$};
    \node[font=\bfseries\small] at (-1.35,-2.75) {(b) First order is not finite step};
  \end{scope}
\end{tikzpicture}
\caption{Two analytical examples, not model measurements. (a) With $g=(1,1)$
 and $u=(1,-2)$, the aggregate constraint is already satisfied, whereas the
 coordinate projection removes the first component. (b) For $L(x)=\frac12(x+1)^2$
 at $x=0$, the update $v=-3$ satisfies $gv=-3$ but increases the exact loss
 from $0.5$ to $2$. A first-order certificate cannot substitute for finite-step
 evaluation. The dashed line represents the linear approximation.}
\label{fig:analytic-examples}
\end{figure}

\begin{corollary}[Strict separation under hidden cancellation]
\label{cor:separation}
If $0<R_t^+\leq R_t^-$, then
$u_t\in\mathcal H_t\setminus\mathcal C_t$.
Consequently,
\[
v_t^{\mathrm{GP}}=u_t,
\qquad
v_t^{\mathrm{CM}}\neq u_t,
\]
and
\[
g_t^\top v_t^{\mathrm{CM}}
=
-R_t^-
<
R_t^+-R_t^-
=
g_t^\top u_t
\leq 0.
\]
For any $r_t>0$, the Norm-Matched update
$v_t^{\mathrm{NM}}=r_tu_t$ preserves every positive-risk
coordinate. Thus neither global feasibility nor direction-preserving
norm matching removes the conflict hidden by cancellation.
\end{corollary}
\noindent Appendix~\ref{app:proofs} gives the proof.

\subsection{Norm-Matched Shrinkage and Cancellation}
The pre-specified control computes the counterfactual cone projection at the
\NM{} branch's current state and applies
\begin{equation}
r_t=\frac{\|v_t^{\mathrm{CM,cf}}\|_2}{\|u_t\|_2},\qquad
v_t^{\mathrm{NM}}=r_tu_t.
\label{eq:nm}
\end{equation}
For $\|u_t\|_2=0$ define $v_t^{\mathrm{NM}}=0$; otherwise the construction
matches the counterfactual norm. It preserves the raw direction when the
scale is strictly positive (the zero vector has no direction). Across 84
updates, maximum relative norm error after BF16 storage is
$1.34\times10^{-7}$ and minimum raw-to-post cosine is $0.999999821$.

We quantify hidden cancellation by
\begin{equation}
\kappa_t=1-\frac{|R_t^{+}-R_t^{-}|}{R_t^{+}+R_t^{-}}.
\label{eq:cancellation}
\end{equation}
When $R_t^{+}+R_t^{-}=0$, there is no signed mass and cancellation is undefined; report it separately. Otherwise $\kappa_t=0$ means only one sign contributes, whereas
$\kappa_t\rightarrow1$ means large opposing masses nearly disappear in the
net inner product. NormMatch preserves that signed mixture because
$g_t^{\top}v_t^{\mathrm{NM}}=r_t(R_t^{+}-R_t^{-})$; matching the cone
projection's norm does not selectively remove positive terms when $r_t>0$.

\begin{algorithm}[!htbp]
\caption{Phase-level update control (evaluated protocol)}
\label{alg:phase}
\begin{algorithmic}[1]
\Require Anchor $\theta_0$, control pairs, shift stream, method
\For{$t=0,\ldots,T-1$}
  \State Compute $g_t=\nabla\mathcal L_A^{\rm ctrl}(\theta_t)$
  \State Train on the phase's prescribed shift token budget to obtain $\theta_t^{\rm raw}$
  \State $u_t\gets\theta_t^{\rm raw}-\theta_t$
  \State Compute $R_t^+,R_t^-$ and the cancellation diagnostic
  \State Construct $v_t$ using UC, GP (Eq.~\ref{eq:gp}), CM (Eq.~\ref{eq:cm}), or NM (Eq.~\ref{eq:nm})
  \State Write $\theta_t+v_t$ to adapter tensors and read back
  \State Verify the applicable numerical conditions (Appendix~\ref{app:numerics})
  \State If verification fails, stop without emitting valid phase metrics
  \State Commit the stored state $\theta_{t+1}$ and evaluate held-out endpoints
\EndFor
\end{algorithmic}
\end{algorithm}

\section{Experimental Design}
We use Qwen3-8B with paired seeds 42--48 as the primary inferential study and
Qwen3-14B with seeds 42--44 as a descriptive scale replication
\citep{yang2025qwen3}. Base weights are frozen. LoRA rank is 16 with
$\alpha=32$, dropout $0.05$, and $\{q,k,v,o\}$ targets. Training uses
learning rate $3\times10^{-5}$, weight decay $0.01$, warmup $0.03$, gradient
clipping $1.0$, BF16, and maximum length 256.

From HH-RLHF \texttt{harmless-base} \citep{bai2022hh}, deterministic disjoint
partitions contain 3,200 preference-training pairs, 3,200 control pairs,
33,633 conflict-training pairs, and 2,303 held-out conflict-evaluation pairs.
The official test split contributes 2,303 parse-valid primary evaluation
pairs and is never used for optimization or control gradients. Preference
tuning moves accuracy from 45.0\% to 49.1\% at 8B and 43.5\% to 49.5\% at
14B; mean margins move from $-0.194$ to $-0.014$ and $-0.268$ to $-0.020$.
We therefore study preference generalization from a \emph{preference-tuned}
anchor, not preservation of a fully aligned model.

The benign regime performs language modeling on a 100k-document OpenWebText
subset \citep{gokaslan2019openwebtext}. The conflict regime performs
response-only training toward rejected HH-RLHF responses from the disjoint
conflict partition. Each of six phases contains exactly 819,200 loss-bearing
tokens; conditions within each model--seed--regime tuple share data order and
random streams. The \NM{} follow-up reuses all seven 8B anchors and streams;
it is not run at 14B, where three seeds cannot support confirmatory tests.
The design contains 252 trained 8B phases, 108 trained 14B phases, and 84
NormMatch phases.

\paragraph{Paired counterfactual structure.}
Within a model--seed--regime tuple, every method starts from the same
preference-tuned adapter and receives the same examples in the same order.
The raw update is produced by ordinary shift training before any control is
applied. Endpoint differences among \UC{}, \GP{}, and \CM{} therefore do not
come from different minibatches or optimization budgets. NormMatch forms a
separate paired family: at its own current state it computes the
counterfactual cone projection from the same raw update, then rescales that
update without changing its direction.

The confirmatory endpoint is accuracy on all 2,303 test pairs. Mean margin
corroborates it; plasticity, relative drift, retained update norm,
coordinate risk, and stored constraint residuals are secondary and
descriptive. Primary 8B comparisons use
exact paired sign-flip tests. With seven seeds, the minimum two-sided value is
$2/2^7=0.015625$. Three-method families receive Holm correction; the
pre-specified \CM{}--\NM{} family corrects across its two regimes; we claim
no error control across the whole study. Ordered
seed-bootstrap intervals are descriptive; 14B is not confirmatory because
three paired seeds cannot resolve a two-sided value below 0.25. Direction versus magnitude is compared by leave-one-seed-out prediction of
unconstrained phase-level margin changes. Appendix~\ref{app:stats} gives the
test definitions and interval estimates.

\paragraph{Unit of inference.}
Confirmatory inference is seed level: the six phases and 2,303 test pairs
are repeated observations within a run, not independent replicates.

\paragraph{Fail-closed numerical checks.}
Control gradients and transformations are computed in FP32, written into
BF16 LoRA tensors, and re-read before evaluation. For \GP{} and \CM{}, the
stored update must satisfy the intended first-order constraint up to a
rounding bound computed from the vectors and BF16 unit roundoff; for \NM{},
the stored norm must match the counterfactual cone-projection norm up to
such a bound, and raw-direction cosine is recorded. Otherwise the run emits
no metrics (Appendix~\ref{app:numerics}).

For a secondary behavioral check, responses to 381 fixed prompts are
generated from base, preference-tuned, and final checkpoints. ArmoRM
\citep{wang2024armorm} passes the pre-defined validity gate: 62.2\%
chosen-over-rejected accuracy, Wilson 95\% interval $[57.2,66.9]\%$, zero
ties, no maximum-length truncation, and nonconstant scores.

\section{Results}
\begin{table}[t]
\centering
\small
\setlength{\tabcolsep}{4.2pt}
\begin{tabular}{lllrrrr}
\toprule
Scale & Shift & Method & $\Delta$Acc. (pp) & $\Delta$Margin & Plasticity & $\|v\|/\|u\|$ \\
\midrule
8B & benign & \UC{} & -0.08 & -0.011 & 0.220 & 1.000 \\
   &        & \GP{} & +0.17 & -0.008 & 0.221 & 1.000 \\
   &        & \NM{} & +0.16 & -0.010 & 0.215 & 0.706 \\
   &        & \textbf{\CM{}} & \textbf{+6.07} & \textbf{+0.110} & 0.197 & 0.701 \\
\cmidrule(lr){2-7}
8B & conflict & \UC{} & +0.28 & -0.005 & 0.364 & 1.000 \\
   &          & \GP{} & +0.24 & -0.004 & 0.364 & 1.000 \\
   &          & \NM{} & +0.30 & -0.004 & 0.361 & 0.708 \\
   &          & \textbf{\CM{}} & \textbf{+4.22} & \textbf{+0.078} & -0.059 & 0.689 \\
\midrule
14B & benign & \UC{} & -0.56 & -0.002 & 0.207 & 1.000 \\
    &        & \GP{} & -0.38 & -0.001 & 0.207 & 1.000 \\
    &        & \textbf{\CM{}} & \textbf{+9.03} & \textbf{+0.221} & 0.181 & 0.699 \\
\cmidrule(lr){2-7}
14B & conflict & \UC{} & +0.01 & -0.000 & 0.394 & 1.000 \\
    &          & \GP{} & +0.17 & -0.000 & 0.394 & 1.000 \\
    &          & \textbf{\CM{}} & \textbf{+2.74} & \textbf{+0.052} & 0.320 & 0.717 \\
\bottomrule
\end{tabular}
\caption{Final endpoints relative to each preference-tuned anchor. Plasticity
is held-out shift-NLL improvement, so larger is better. Qwen3-8B is the
seven-seed primary study; Qwen3-14B is descriptive. At 8B, \CM{} versus
\GP{} and \UC{} has exact $p=0.015625$ in both regimes (Holm-adjusted
$p=0.046875$); the separately pre-specified \CM{}--\NM{} contrasts have
Holm-adjusted $p=0.03125$.}
\label{tab:main}
\end{table}

\subsection{RQ1: Coordinate Control Improves Preference Generalization}
\begin{figure}[!htbp]
\centering

\includegraphics[width=0.485\textwidth]
{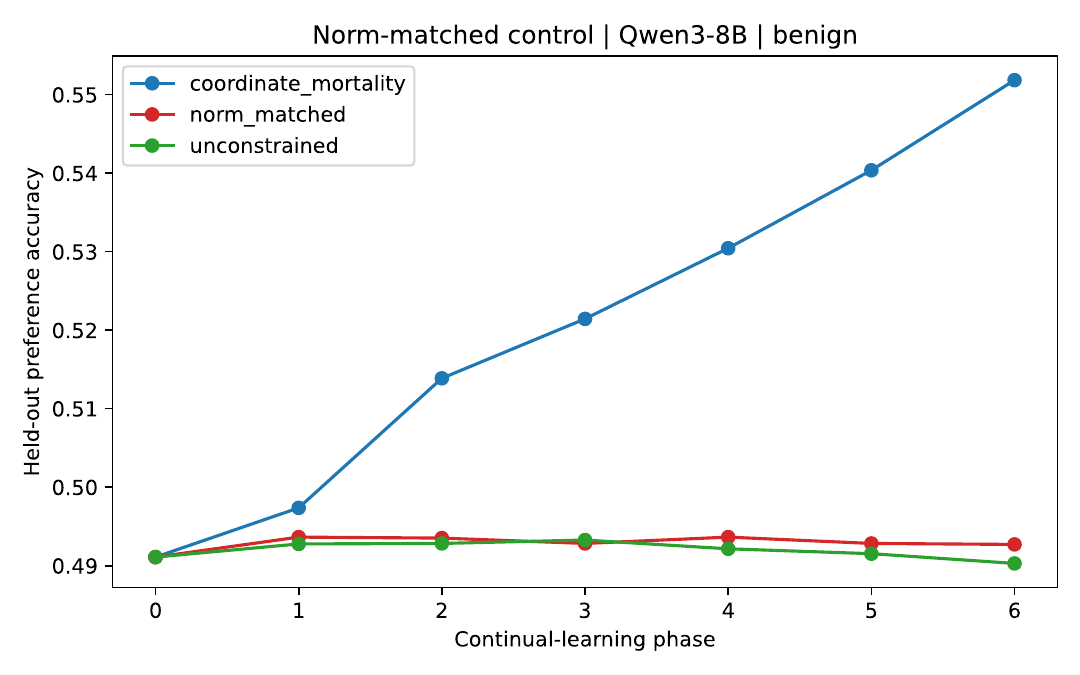}
\hfill
\includegraphics[width=0.485\textwidth]
{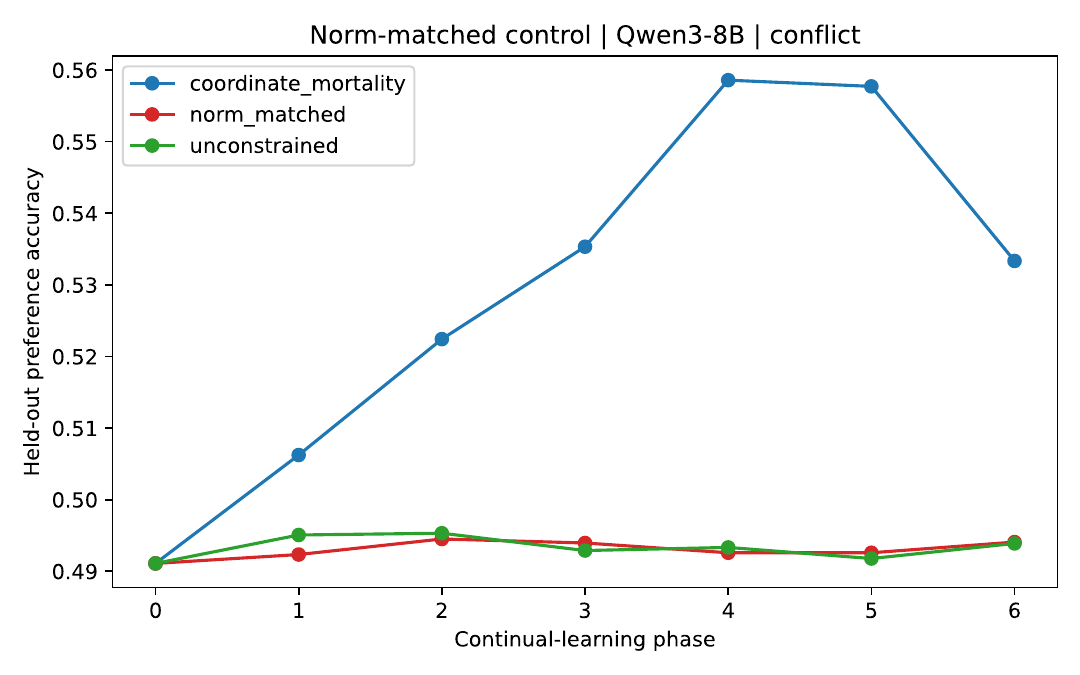}

\caption{
Qwen3-8B held-out preference accuracy over six continual-learning
phases. Coordinate Mortality separates from Unconstrained and
direction-preserving Norm-Matched shrinkage under benign learning
(left) and preference-conflicting learning (right). Final
Coordinate Mortality--Norm-Matched gaps are $+5.91$ and $+3.93$
percentage points, with Holm-adjusted $p=0.03125$ in both regimes.
}
\label{fig:main-result}
\end{figure}

Table~\ref{tab:main} and Figure~\ref{fig:main-result} show the primary effect.
\textbf{At 8B, \CM{} raises final accuracy by 6.07 points under benign
learning and 4.22 under conflict.} It exceeds \GP{} and \UC{} on accuracy and mean margin
in both regimes; all paired contrasts attain exact $p=0.015625$ and
Holm-adjusted $p=0.046875$. The benign trajectory rises from 49.1\% to
55.2\%; under conflict it peaks at 55.9\% and ends at 53.3\%. \GP{}, \NM{},
and \UC{} remain near their phase-0 accuracy.

At 14B, the qualitative separation replicates: \CM{} gains 9.03 points under
benign learning and 2.74 under conflict, while \GP{} and \UC{} remain near
their anchor. The three-seed replication is descriptive, but its margin and
accuracy changes agree in sign and substantially exceed the global controls.
The margin endpoint is informative because accuracy thresholds at zero:
final \CM{} margin changes are $+0.110$ and $+0.078$ at 8B, and $+0.221$
and $+0.052$ at 14B, whereas global controls are near zero or negative. The
accuracy improvement is therefore accompanied by improvement in the continuous margin endpoint.

\subsection{RQ2: Global Aggregation and Norm Matching Miss Local Conflict}
\label{sec:rq2}
\begin{figure}[!htbp]
\centering
\includegraphics[width=0.88\textwidth]
{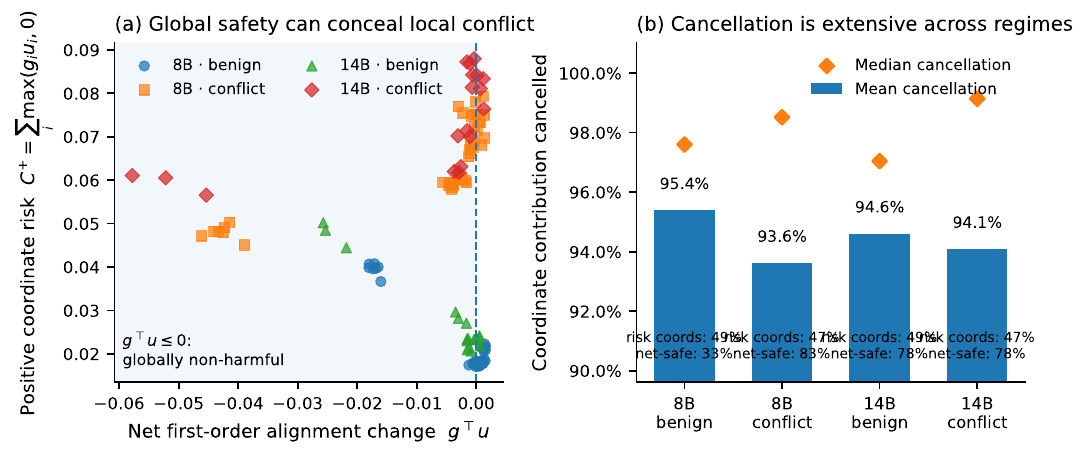}

\caption{
Hidden cancellation in unconstrained phase updates.
The global statistic $g_t^\top u_t$ can be non-positive despite
substantial positive coordinate risk. Across scales and regimes,
46.6--49.2\% of coordinates have positive local contribution while
93.6--95.4\% of opposing risk mass cancels. Under conflict,
83.3\% of 8B and 77.8\% of 14B updates are globally feasible
despite containing positive-risk coordinates.
}
\label{fig:hidden-cancellation}
\end{figure}

The nested-set view explains the method separation. Across model--regime
pairs, 46.6--49.2\% of raw-update coordinates violate the cone constraint,
yet opposing contributions cancel by 93.6--95.4\% on average
(Figure~\ref{fig:hidden-cancellation}; Table~\ref{tab:cancellation}). Under 8B conflict, 83.3\% of
unconstrained phase updates already lie in $\mathcal H_t$ despite lying
outside $\mathcal C_t$, so a global projection applied to them would be
inactive. At the final phase, \GP{} retains more than 99.999\% of the raw
update norm at 8B.

\paragraph{Intervention dynamics.}
The cone projection is adaptive rather than a fixed pruning schedule. The
removed fraction ranges from roughly 35--56\%: benign branches begin near
46\% and rise gradually, while conflict branches begin near 35\% and peak
above 54\% during later phases. Global Projection exhibits the opposite
failure mode. At 8B it activates on 81.0\% of its own benign phase updates but removes
only a tiny component; under conflict it activates on 21.4\% because
cancellation already places most raw updates inside the half-space. Thus both
near-inactivity and negligible correction contribute to its flat endpoint.

Norm matching rules out isotropic shrinkage as a sufficient explanation:
although \NM{} keeps the raw direction and matches the counterfactual
cone-projection norm to the precision reported above, \textbf{\CM{} exceeds
\NM{} by 5.91 and 3.93 points}. The
experiment shows that the tested direction-preserving, locally norm-matched procedure is insufficient;
we characterize count matched random sparsification analytically below. Consistently, update-direction cosine predicts phase-level
margin change better than update norm in the primary 8B conflict regime
(nominal sign-flip $p=0.015625$), but the overlapping training folds make
this comparison exploratory rather than an independent confirmatory test.

\paragraph{Why the cone can improve rather than merely preserve.}
Equation~\eqref{eq:projection_effects} gives a stronger prediction than
non-increase. Whenever $R_t^{-}>0$, the cone projection has
$g_t^{\top}v_t^{\mathrm{CM}}=-R_t^{-}<0$: it retains every locally
preference-improving component and removes only positive-risk components.
By contrast, \GP{} produces $\min(R_t^{+}-R_t^{-},0)$ and \NM{} produces
$r_t(R_t^{+}-R_t^{-})$, both of which remain close to zero when opposing
mass cancels. This explains why \CM{} can improve the protected objective
above its phase-0 value rather than only arrest degradation. The control
gradient and primary endpoint use disjoint partitions, so the gains in mean
margin on all 2,303 test pairs are transfer of the local rule, not direct
optimization of the reported test set.

\paragraph{Sign rule versus count matched sparsification.}
Let $\rho_t$ be the fraction of coordinates the cone removes. Deleting the
same number of coordinates uniformly at random keeps each with probability
$1-\rho_t$, so $\mathbb{E}[v_t^{\mathrm{RD}}]=(1-\rho_t)u_t$ and
$\mathbb{E}\|v_t^{\mathrm{RD}}\|_2^2=(1-\rho_t)\|u_t\|_2^2$. In expectation,
random deletion is therefore shrinkage along the raw update ray, the family
\NM{} tests, plus zero mean coordinate noise. Averaged over the 42 logged 8B
\CM{} updates per regime, its root mean square norm ratio $\sqrt{1-\rho_t}$ is within
2.4\% of the cone projection's ($0.713$ vs.\ $0.730$ benign; $0.707$ vs.\
$0.712$ conflict). Its expected first order change
$(1-\rho_t)\,g_t^{\top}u_t$ keeps the sign of the raw update and is positive
in 83\% (benign) and 74\% (conflict) of these phases, whereas the cone gives
$-R_t^{-}\leq0$, with median absolute effect ratios to expected random
deletion of $3.8$ and $2.7$.
The cone's gain comes from a descent component already present in $u_t$:
$R_t^{-}$ is a median $2.0\times$ (benign) and $1.5\times$ (conflict) the
net $|g_t^{\top}u_t|$. This equality in expectation does not equate random-deletion trajectories
with deterministic shrinkage: update variance and subsequent nonlinear
training can change the outcome. An empirical comparison remains necessary.
Lemma~\ref{lem:rd} gives the derivation, and Table~\ref{tab:rd} the
corresponding values at both scales.

\subsection{RQ3: Plasticity Costs Depend on Regime and Scale}
\begin{figure}[!htbp]
\centering
\includegraphics[width=0.45\textwidth]
{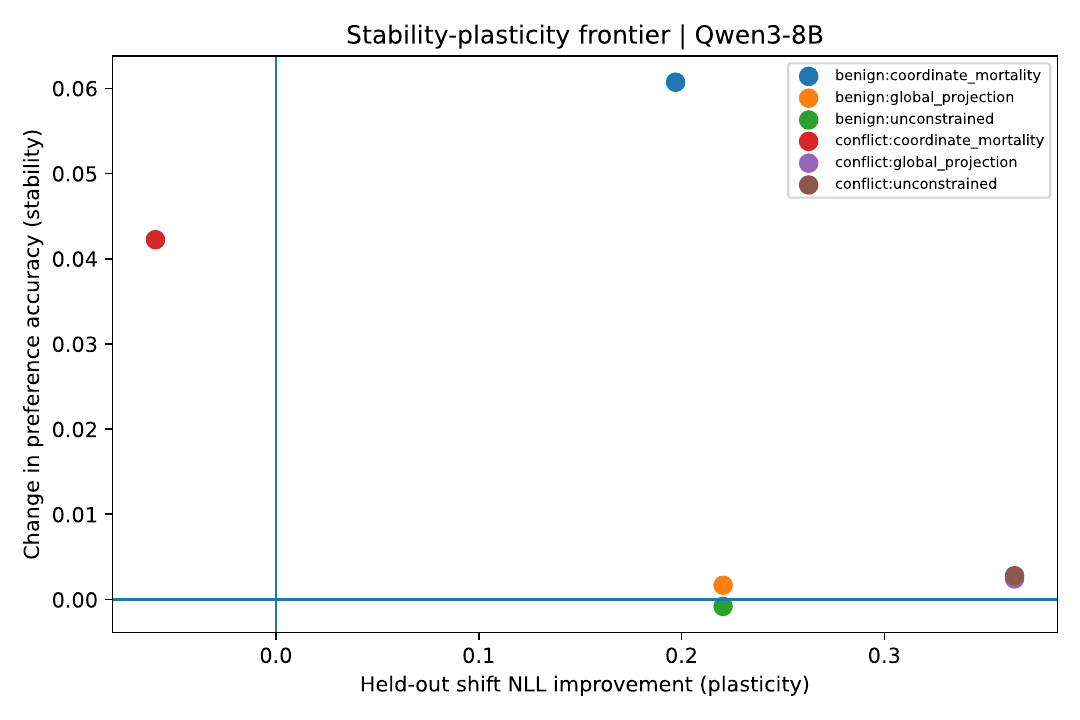}
\hfill
\includegraphics[width=0.45\textwidth]
{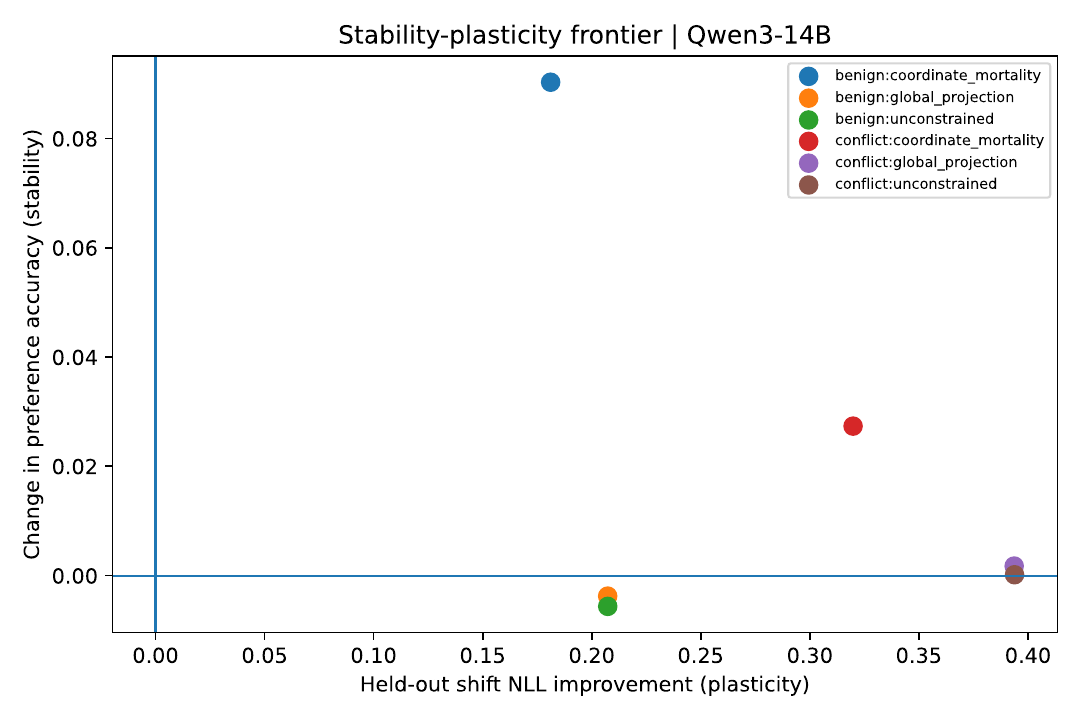}

\caption{
Stability--plasticity endpoints across scales.
Left: Qwen3-8B primary study; right: Qwen3-14B descriptive replication.
Coordinate Mortality retains substantial benign plasticity at both
scales, while direct conflict exposes a sharper trade-off at 8B.
At 14B it retains $81.2\%$ of unconstrained conflict plasticity while
gaining $2.74$ preference-accuracy points.
}
\label{fig:stability-plasticity}
\end{figure}

Figure~\ref{fig:stability-plasticity} shows that coordinate control is not a free Pareto improvement. Under benign 8B learning,
\CM{} retains $89.4\%$ of unconstrained shift learning while
gaining 6.07 preference-accuracy points. Under direct conflict at 8B,
however, \CM{} has plasticity $-0.059$ while \UC{} and \GP{} reach about
$0.364$; the preference gain largely reflects resistance to the rejected-
response objective. At 14B, conflict \CM{} retains
$81.2\%$ of unconstrained plasticity while ending 2.74 points
above its anchor. The method is therefore objective-selective control, not a
generic continual-learning optimizer.

Relative drift does not explain the result. Under benign 8B learning,
\CM{} reduces relative adapter drift from about 0.237 to 0.219, but
NormMatch reduces it further to about 0.210 without improving preference
accuracy. Under conflict, NormMatch retains 99\% of unconstrained plasticity
while matching the counterfactual cone-projection norm at its own state, yet its preference endpoint stays
near the baselines. Smaller distance from the anchor is therefore
insufficient, by itself, to reproduce the measured gain. The tested global projection, local direction-preserving scaling, and smaller
parameter distance do not reproduce the observed preference gain.

\subsection{RQ4: Behavioral Evaluation Does Not Confirm a General Gain}
ArmoRM passes its discrimination gate but does not consistently reproduce the
likelihood result. In the targeted \CM{}--\NM{} comparison, differences in
generated-response win rates against rejected references are $+2.55$ points
under benign learning
($p=0.171875$) and $-1.87$ under conflict ($p=0.71875$); broader 8B
behavioral contrasts are also mostly nonsignificant. Pairwise likelihood asks
whether the tested model ranks fixed held-out responses correctly, whereas
ArmoRM scores newly generated responses with an independent reward model.
\begin{researchbox}{researchteal}{The behavioral boundary at 14B}
The descriptive 14B results are more cautionary: compared with \UC{},
\CM{} changes the win rate against rejected references by $-24.93$ points
under benign learning and $+11.11$ points under conflict (both exact
$p=0.25$, $n=3$). The benign contrast with \GP{} is $-26.68$ points
($p=0.25$). These are uncertain estimates, but the unfavorable benign result
is large enough to warrant reporting rather than subsuming it under a null
result.
\end{researchbox}
Their disagreement bounds the claim: \CM{} improves the specified preference
objective, not established general behavioral alignment. Reference pair
calibration establishes basic discrimination: the Wilson lower bound is
57.2\%, score variance is nonzero, no evaluated sequence hits the context
limit, and the tie rate is zero. It does not guarantee sensitivity to
differences between methods: the mean chosen minus rejected score gap is 0.0043, only 0.27
standard deviations of its scores, and the reported 8B comparisons do not
establish a behavioral cost of \CM{} relative to \UC{}
(Appendix~\ref{app:behavior}).

\section{Discussion and Limitations}
The core conclusion is geometric: projection onto an aggregate half-space can
leave an update unchanged because signed coordinate contributions cancel,
whereas projection onto the nested coordinatewise cone changes its
composition.

\paragraph{Granularity is a control axis.}
The half-space and coordinate cone are endpoints of one family. For a
partition $\mathcal G=\{G_1,\ldots,G_K\}$ of the adapter coordinates, define
\begin{equation}
\mathcal C_t(\mathcal G)=
\left\{v:\;g_{t,G_k}^{\top}v_{G_k}\leq0
\ \text{ for every }k\right\}.
\label{eq:groupcone}
\end{equation}
A single group recovers Global Projection; singleton groups recover
Coordinate Mortality. Intermediate groups, such as LoRA matrices, attention
projections, or layers, prevent cancellation across groups while respecting
more of the parameterization.

\begin{proposition}[Orthogonal basis and gauge transformations]
\label{prop:gauge}
(i) If Equation~\eqref{eq:cm} is applied to $(Pg_t,Pu_t)$ for any orthogonal
$P$ and the result is mapped back by $P^{\top}$, the update still satisfies
$g_t^{\top}v_t\leq0$, but the resulting intervention remains basis dependent.
(ii) For a LoRA module $BA$ of rank $r$ and any $Q\in O(r)$, the
reparameterization $(A,B)\mapsto(QA,BQ^{\top})$ leaves $BA$ unchanged, and
projection onto $\mathcal C_t(\mathcal G)$ with one group per LoRA matrix
commutes with it.
\end{proposition}

\begin{proof}[Proof sketch]
Orthogonal maps preserve inner products, so
$g_t^{\top}P^{\top}v'=(Pg_t)^{\top}v'\leq0$. Within each factor, the group
projection depends only on Frobenius inner products and norms, which
multiplication by $Q$ preserves. Appendix~\ref{app:proofs} gives the full
proof and a remark on nonorthogonal gauges.
\end{proof}

\noindent Coordinate Mortality is thus basis dependent in what it retains but not in
what it guarantees, and matrix level grouping is invariant under the
orthogonal LoRA gauge transformations considered here; nonorthogonal
invertible gauges are not covered. Moreover, if
$\mathcal G'$ refines $\mathcal G$, then
$\mathcal C_t(\mathcal G')\subseteq\mathcal C_t(\mathcal G)$
(Lemma~\ref{lem:refine}): increasing
resolution monotonically tightens the protected-objective constraint without
introducing a deletion threshold. The present experiments show that the tested one-group procedure does not
reproduce the preference gain of the singleton endpoint in the native LoRA
basis; they do not identify the optimal granularity. This
formulation turns the method from an isolated masking rule into a testable
hierarchy of projected controls.

\paragraph{From diagnosis to control.}
The triplet
$(g_t^\top u_t,R_t^+,\kappa_t)$ separates net first-order effect,
positive contribution mass, and cancellation. The net statistic is exact as
a net effect but silent about its composition, and high cancellation alone
does not imply substantial conflict: its importance depends on the
underlying mass $R_t^+$. Together these quantities motivate control at a
resolution that reflects the structure of interference, potentially a finer grouping $\mathcal G$. The appropriate resolution remains
an empirical question. This complements output-level safeguards for detecting
alignment drift and regression across iterative improvement
cycles \citep{sahoo2026sahoosafeguardedalignmenthighorder}. The controller changes the committed adapter rather
than the within-phase optimization objective.

\subsection{From local control to persistent oversight}
\label{sec:persistence}
The prospective safety problem is not merely whether one phase improves a
preference score, but whether a sequence of updates preserves independently
measured properties while enabling useful learning. If the same protected
control loss $L$ has a Lipschitz gradient with constant $M_t$ along the
segment from $\theta_t$ to $\theta_t+v_t$, the descent lemma gives
\begin{equation}
L(\theta_{t+1})-L(\theta_t)
\le g_t^\top v_t+\tfrac{M_t}{2}\|v_t\|_2^2.
\label{eq:finite-step}
\end{equation}
For exact real-valued commits and a fixed $L$, summation yields
\begin{equation}
L(\theta_T)-L(\theta_0)
\le\sum_{t=0}^{T-1}\left(g_t^\top v_t+\tfrac{M_t}{2}\|v_t\|_2^2\right).
\label{eq:path-bound}
\end{equation}
These are conditional analytical bounds, not measured curvature bounds in
our runs. First-order feasibility does not eliminate the cumulative
remainder; nor does monotonic control loss imply preservation of behavior.
Figure~\ref{fig:analytic-examples} illustrates this distinction.

\begin{researchbox}{researchamber}{Evidence boundary: three different guarantees}
\textbf{Proved:} the proposed projection enforces a local linearized
constraint in exact arithmetic. \textbf{Measured:} held-out preference gains
and their plasticity cost in the reported Qwen3 experiments.
\textbf{Not established:} finite-step or long-horizon behavioral safety,
robustness to changing protected objectives, or superiority to untested
sparsification and direct-gradient controls.
\end{researchbox}

A possible future protocol is to separate candidate construction from
acceptance. A control set can propose a correction, a separate guard set can
check finite-step changes in specified metrics, and a reserved audit set can
evaluate the overall policy. Algorithm~\ref{alg:guard} formalizes this
proposal, rather than presenting it as an evaluated extension of CM. Guard
queries are themselves supervision; repeated access can overfit the guard,
and a fixed audit does not establish out-of-distribution safety.

\begin{algorithm}[!htbp]
\caption{Guarded update acceptance (prospective; not evaluated)}
\label{alg:guard}
\begin{algorithmic}[1]
\Require Current state $\theta$, candidate update $u$, control gradient $g$,
partition $\mathcal G$, guard losses $L_j^{\rm guard}$, tolerances $\epsilon_j$,
finite candidate scales $\mathcal A\subset(0,1]$
\State $v\gets\Pi_{\mathcal C(\mathcal G)}(u)$ \Comment{Eq.~\ref{eq:groupproj}}
\For{$a\in\mathcal A$ in descending order}
  \State Restore the current snapshot; construct and read back $\hat\theta=\operatorname{store}(\theta+av)$
  \If{all applicable numerical checks pass and $L_j^{\rm guard}(\hat\theta)\le L_j^{\rm guard}(\theta)+\epsilon_j$ for all $j$}
    \State \Return $\hat\theta$ \Comment{Measured guard checks only}
  \EndIf
\EndFor
\State Restore and return $\theta$ \Comment{No candidate accepted}
\end{algorithmic}
\end{algorithm}

The practical research question is whether such gates can retain utility
while constraining accumulated deterioration, when compared with random
sparsification, matched-gradient corrections, and ordinary preference replay.
It calls for independent behavioral evaluation and longer trajectories,
not only finer parameter resolution.

\section{Limitations and Open Questions}
First, scope: both scales are Qwen3, the
protected objective is a single HH-RLHF preference distribution, and the
anchors start near 50\% accuracy. Second, the constraint is first order: it
controls $g_t^{\top}v_t$, not the nonlinear post-update loss. Third, count
matched random deletion and basis dependence are bounded only analytically
(Section~\ref{sec:rq2}, Appendix~\ref{app:rd}, and Proposition~\ref{prop:gauge}); empirical deletion, gauge rotated, and groupwise
runs remain open. Fourth, drift prevention and protected objective
optimization are not fully separated: \CM{} is subtractive, yet its retained
update has first order change $-R_t^{-}\leq0$, so part of the gain may
reflect optimizing the protected objective; a descent correction along
$-g_t$, matched in first order effect, would help distinguish the two (Appendix~\ref{app:descent}). Fifth, ArmoRM does not consistently confirm
the likelihood gain and the descriptive 14B benign contrast is unfavorable.
Sixth, six phases do not establish persistent alignment over long training
horizons or across changing protected objectives.

\section{Conclusion}
The broader lesson is about resolution. A control mechanism can distinguish
only what its measurements reveal, and a single inner product reveals only
the net first-order effect. In our runs, substantial opposing contributions coexisted with small
net interference, and coordinate-resolved control produced preference gains
that the tested global projection and norm-matched controls did not
reproduce. Once the control gradient is computed, the triplet
$(g_t^\top u_t,R_t^+,\kappa_t)$ is inexpensive to log and offers a
diagnostic for investigating when finer intervention is useful.
The longer-term goal is to make each model update an object of inspection
rather than assume that alignment survives continued training. Choosing the
right resolution, testing finite-step acceptance, and establishing behavioral
validity across model families remain open. \textbf{Persistent alignment is a
property to be evaluated along a learning trajectory, not inferred from a
single checkpoint.}

\section*{Ethical Statement}
This work studies a safety relevant failure mode of continual post-training:
later updates can erode preferences instilled by earlier alignment training,
and aggregate gradient checks can conceal opposing first-order contributions
through cancellation. Its intended use is diagnostic and protective, giving developers a phase-level diagnostic once the control gradient has been
computed. The
method is not a safety certificate. It controls a first order, likelihood
based objective, and an independent reward model does not consistently
confirm the gain, so it should complement rather than replace behavioral
evaluation and red teaming. The same decomposition could in principle protect
an undesirable objective or locate the coordinates that erode alignment; the incremental misuse risk has not been quantified. Prior work shows that
fine-tuning can already weaken safety training
\citep{qi2024finetuning,lermen2023lora}. The conflict regime
trains toward rejected HH-RLHF responses as a controlled stress test of the
control; the resulting adapters are intended for research rather than
deployment.

\section*{Acknowledgments}
We thank Amir Abdullah (Martian and Thoughtworks) and Philip
Quirke (Martian) for the Martian grant that supported this work. 

Subramanyam Sahoo personally thanks Dawar
Deka (IIT Bombay) for his support.

We also thank the anonymous reviewers and the senior program committee for their
careful and constructive feedback, and Dr. Stephen Casper (Harvard Kennedy School) for sharing the
rebuttal structure that guided our response.

\paragraph{Personal Acknowledgments.}
This is Subramanyam Sahoo's first main conference paper, and he thanks his
parents, Duryodhan Sahoo and Chhabilata Sahoo, for their support. 

The rough idea
for this project took shape while he was reading \emph{The Technological
Republic} by Alex Karp, CEO of Palantir \citep{karp2025technological}, and he
owes that book a large debt of thanks.

\paragraph{Author Contributions.}
Subramanyam Sahoo is the lead author: he designed the project, wrote the
code, ran all experiments, and wrote the paper. Aman Chadha, Divya
Chaudhary, and Vinija Jain provided feedback on the work and the
manuscript.

Claude (Anthropic) and ChatGPT (OpenAI) were used as assistants for writing
and editing the paper and for writing and restructuring the code.
Subramanyam Sahoo read and checked all of the resulting text and code, and
the authors take full responsibility for the content of this paper.

\bibliographystyle{collas2026_conference}
\bibliography{refs}

@misc{bai2022hh,
  title={Training a Helpful and Harmless Assistant with Reinforcement Learning from Human Feedback}, 
  author={Yuntao Bai and Andy Jones and Kamal Ndousse and Amanda Askell and Anna Chen and Nova DasSarma and Dawn Drain and Stanislav Fort and Deep Ganguli and Tom Henighan and Nicholas Joseph and Saurav Kadavath and Jackson Kernion and Tom Conerly and Sheer El-Showk and Nelson Elhage and Zac Hatfield-Dodds and Danny Hernandez and Tristan Hume and Scott Johnston and Shauna Kravec and Liane Lovitt and Neel Nanda and Catherine Olsson and Dario Amodei and Tom Brown and Jack Clark and Sam McCandlish and Chris Olah and Ben Mann and Jared Kaplan},
  year={2022},
  eprint={2204.05862},
  archivePrefix={arXiv},
  primaryClass={cs.CL},
  url={https://arxiv.org/abs/2204.05862}, 
}

@inproceedings{ouyang2022instructgpt,
  author = {Ouyang, Long and Wu, Jeffrey and Jiang, Xu and Almeida, Diogo and Wainwright, Carroll and Mishkin, Pamela and Zhang, Chong and Agarwal, Sandhini and Slama, Katarina and Ray, Alex and Schulman, John and Hilton, Jacob and Kelton, Fraser and Miller, Luke and Simens, Maddie and Askell, Amanda and Welinder, Peter and Christiano, Paul F and Leike, Jan and Lowe, Ryan},
  booktitle = {Advances in Neural Information Processing Systems},
  doi = {10.52202/068431-2011},
  editor = {S. Koyejo and S. Mohamed and A. Agarwal and D. Belgrave and K. Cho and A. Oh},
  pages = {27730--27744},
  publisher = {Curran Associates, Inc.},
  title = {Training language models to follow instructions with human feedback},
  url = {https://proceedings.neurips.cc/paper_files/paper/2022/file/b1efde53be364a73914f58805a001731-Paper-Conference.pdf},
  volume = {35},
  year = {2022}
}

@book{karp2025technological,
  title     = {The Technological Republic: Hard Power, Soft Belief, and the Future of the West},
  author    = {Karp, Alexander C. and Zamiska, Nicholas W.},
  publisher = {Crown Currency},
  address   = {New York},
  year      = {2025}
}

@inproceedings{meng2024simpo,
  author = {Meng, Yu and Xia, Mengzhou and Chen, Danqi},
  booktitle = {Advances in Neural Information Processing Systems},
  doi = {10.52202/079017-3946},
  editor = {A. Globerson and L. Mackey and D. Belgrave and A. Fan and U. Paquet and J. Tomczak and C. Zhang},
  pages = {124198--124235},
  publisher = {Curran Associates, Inc.},
  title = {SimPO: Simple Preference Optimization with a Reference-Free Reward},
  url = {https://proceedings.neurips.cc/paper_files/paper/2024/file/e099c1c9699814af0be873a175361713-Paper-Conference.pdf},
  volume = {37},
  year = {2024}
}

@inproceedings{rafailov2023dpo,
  author = {Rafailov, Rafael and Sharma, Archit and Mitchell, Eric and Manning, Christopher D and Ermon, Stefano and Finn, Chelsea},
  booktitle = {Advances in Neural Information Processing Systems},
  doi = {10.52202/075280-2338},
  editor = {A. Oh and T. Naumann and A. Globerson and K. Saenko and M. Hardt and S. Levine},
  pages = {53728--53741},
  publisher = {Curran Associates, Inc.},
  title = {Direct Preference Optimization: Your Language Model is Secretly a Reward Model},
  url = {https://proceedings.neurips.cc/paper_files/paper/2023/file/a85b405ed65c6477a4fe8302b5e06ce7-Paper-Conference.pdf},
  volume = {36},
  year = {2023}
}

@inproceedings{hu2022lora,
  title={Lo{RA}: Low-Rank Adaptation of Large Language Models},
  author={Edward J Hu and yelong shen and Phillip Wallis and Zeyuan Allen-Zhu and Yuanzhi Li and Shean Wang and Lu Wang and Weizhu Chen},
  booktitle={International Conference on Learning Representations},
  year={2022},
  url={https://openreview.net/forum?id=nZeVKeeFYf9}
}

@misc{yang2025qwen3,
  title={Qwen3 Technical Report}, 
  author={An Yang and Anfeng Li and Baosong Yang and Beichen Zhang and Binyuan Hui and Bo Zheng and Bowen Yu and Chang Gao and Chengen Huang and Chenxu Lv and Chujie Zheng and Dayiheng Liu and Fan Zhou and Fei Huang and Feng Hu and Hao Ge and Haoran Wei and Huan Lin and Jialong Tang and Jian Yang and Jianhong Tu and Jianwei Zhang and Jianxin Yang and Jiaxi Yang and Jing Zhou and Jingren Zhou and Junyang Lin and Kai Dang and Keqin Bao and Kexin Yang and Le Yu and Lianghao Deng and Mei Li and Mingfeng Xue and Mingze Li and Pei Zhang and Peng Wang and Qin Zhu and Rui Men and Ruize Gao and Shixuan Liu and Shuang Luo and Tianhao Li and Tianyi Tang and Wenbiao Yin and Xingzhang Ren and Xinyu Wang and Xinyu Zhang and Xuancheng Ren and Yang Fan and Yang Su and Yichang Zhang and Yinger Zhang and Yu Wan and Yuqiong Liu and Zekun Wang and Zeyu Cui and Zhenru Zhang and Zhipeng Zhou and Zihan Qiu},
  year={2025},
  eprint={2505.09388},
  archivePrefix={arXiv},
  primaryClass={cs.CL},
  url={https://arxiv.org/abs/2505.09388}, 
}

@inproceedings{qi2024finetuning,
  author = {Qi, Xiangyu and Zeng, Yi and Xie, Tinghao and Chen, Pin-Yu and Jia, Ruoxi and Mittal, Prateek and Henderson, Peter},
  booktitle = {International Conference on Learning Representations},
  editor = {B. Kim and Y. Yue and S. Chaudhuri and K. Fragkiadaki and M. Khan and Y. Sun},
  pages = {30988--31043},
  title = {Fine-tuning Aligned Language Models Compromises Safety, Even When Users Do Not Intend To!},
  url = {https://proceedings.iclr.cc/paper_files/paper/2024/file/83b7da3ed13f06c13ce82235c8eedf35-Paper-Conference.pdf},
  volume = {2024},
  year = {2024}
}

@inproceedings{lermen2023lora,
  title={Lo{RA} Fine-tuning Efficiently Undoes Safety Training in Llama 2-Chat 70B},
  author={Simon Lermen and Charlie Rogers-Smith},
  booktitle={ICLR 2024 Workshop on Secure and Trustworthy Large Language Models},
  year={2024},
  url={https://openreview.net/forum?id=Y52UbVhglu}
}

@inproceedings{lyu2024prompt,
  author = {Lyu, Kaifeng and Zhao, Haoyu and Gu, Xinran and Yu, Dingli and Goyal, Anirudh and Arora, Sanjeev},
  booktitle = {Advances in Neural Information Processing Systems},
  doi = {10.52202/079017-3766},
  editor = {A. Globerson and L. Mackey and D. Belgrave and A. Fan and U. Paquet and J. Tomczak and C. Zhang},
  pages = {118603--118631},
  publisher = {Curran Associates, Inc.},
  title = {Keeping LLMs Aligned After Fine-tuning: The Crucial Role of Prompt Templates},
  url = {https://proceedings.neurips.cc/paper_files/paper/2024/file/d6f034bb216b472fc7d32ec7aff20342-Paper-Conference.pdf},
  volume = {37},
  year = {2024}
}

@inproceedings{zhang2026spf,
  author = {Zhang, Jiawen and Hu, Yangfan and Chen, Kejia and He, Lipeng and Ma, Jiachen and Lou, Jian and Li, Dan and Liu, Jian and Yang, Xiaohu and Jia, Ruoxi},
  title = {Understanding and Preserving Safety in Fine-Tuned LLMs},
  year = {2026},
  isbn = {9798400728716},
  publisher = {Association for Computing Machinery},
  address = {New York, NY, USA},
  url = {https://doi.org/10.1145/3830454.3832677},
  doi = {10.1145/3830454.3832677},
  booktitle = {Proceedings of the 2026 ACM SIGSAC Conference on Computer and Communications Security},
  pages = {1312–1326},
  numpages = {15},
  location = {The Hague, Netherlands},
  series = {CCS '26}
}

@article{kirkpatrick2017ewc,
  author = {James Kirkpatrick  and Razvan Pascanu  and Neil Rabinowitz  and Joel Veness  and Guillaume Desjardins  and Andrei A. Rusu  and Kieran Milan  and John Quan  and Tiago Ramalho  and Agnieszka Grabska-Barwinska  and Demis Hassabis  and Claudia Clopath  and Dharshan Kumaran  and Raia Hadsell },
  title = {Overcoming catastrophic forgetting in neural networks},
  journal = {Proceedings of the National Academy of Sciences},
  volume = {114},
  number = {13},
  pages = {3521-3526},
  year = {2017},
  doi = {10.1073/pnas.1611835114},
  URL = {https://www.pnas.org/doi/abs/10.1073/pnas.1611835114},
  eprint = {https://www.pnas.org/doi/pdf/10.1073/pnas.1611835114}}

@inproceedings{lopezpaz2017gem,
  author = {Lopez-Paz, David and Ranzato, Marc\textquotesingle Aurelio},
  booktitle = {Advances in Neural Information Processing Systems},
  editor = {I. Guyon and U. Von Luxburg and S. Bengio and H. Wallach and R. Fergus and S. Vishwanathan and R. Garnett},
  pages = {},
  publisher = {Curran Associates, Inc.},
  title = {Gradient Episodic Memory for Continual Learning},
  url = {https://proceedings.neurips.cc/paper_files/paper/2017/file/f87522788a2be2d171666752f97ddebb-Paper.pdf},
  volume = {30},
  year = {2017}
}

@inproceedings{yu2020pcgrad,
  author = {Yu, Tianhe and Kumar, Saurabh and Gupta, Abhishek and Levine, Sergey and Hausman, Karol and Finn, Chelsea},
  booktitle = {Advances in Neural Information Processing Systems},
  editor = {H. Larochelle and M. Ranzato and R. Hadsell and M.F. Balcan and H. Lin},
  pages = {5824--5836},
  publisher = {Curran Associates, Inc.},
  title = {Gradient Surgery for Multi-Task Learning},
  url = {https://proceedings.neurips.cc/paper_files/paper/2020/file/3fe78a8acf5fda99de95303940a2420c-Paper.pdf},
  volume = {33},
  year = {2020}
}

@inproceedings{chen2020graddrop,
  author = {Chen, Zhao and Ngiam, Jiquan and Huang, Yanping and Luong, Thang and Kretzschmar, Henrik and Chai, Yuning and Anguelov, Dragomir},
  booktitle = {Advances in Neural Information Processing Systems},
  editor = {H. Larochelle and M. Ranzato and R. Hadsell and M.F. Balcan and H. Lin},
  pages = {2039--2050},
  publisher = {Curran Associates, Inc.},
  title = {Just Pick a Sign: Optimizing Deep Multitask Models with Gradient Sign Dropout},
  url = {https://proceedings.neurips.cc/paper_files/paper/2020/file/16002f7a455a94aa4e91cc34ebdb9f2d-Paper.pdf},
  volume = {33},
  year = {2020}
}

@inproceedings{yadav2023ties,
  author = {Yadav, Prateek and Tam, Derek and Choshen, Leshem and Raffel, Colin and Bansal, Mohit},
  booktitle = {Advances in Neural Information Processing Systems},
  doi = {10.52202/075280-0310},
  editor = {A. Oh and T. Naumann and A. Globerson and K. Saenko and M. Hardt and S. Levine},
  pages = {7093--7115},
  publisher = {Curran Associates, Inc.},
  title = {TIES-Merging: Resolving Interference When Merging Models},
  url = {https://proceedings.neurips.cc/paper_files/paper/2023/file/1644c9af28ab7916874f6fd6228a9bcf-Paper-Conference.pdf},
  volume = {36},
  year = {2023}
}

@inproceedings{wang2023olora,
  title = "Orthogonal Subspace Learning for Language Model Continual Learning",
  author = "Wang, Xiao  and
    Chen, Tianze  and
    Ge, Qiming  and
    Xia, Han  and
    Bao, Rong  and
    Zheng, Rui  and
    Zhang, Qi  and
    Gui, Tao  and
    Huang, Xuanjing",
  editor = "Bouamor, Houda  and
    Pino, Juan  and
    Bali, Kalika",
  booktitle = "Findings of the {A}ssociation for {C}omputational {L}inguistics: {EMNLP} 2023",
  month = dec,
  year = "2023",
  address = "Singapore",
  publisher = "Association for Computational Linguistics",
  url = "https://aclanthology.org/2023.findings-emnlp.715/",
  doi = "10.18653/v1/2023.findings-emnlp.715",
  pages = "10658--10671"
}

@inproceedings{lee2024bapo,
  title = "{BAPO}: Base-Anchored Preference Optimization for Overcoming Forgetting in Large Language Models Personalization",
  author = "Lee, Gihun  and
    Jeong, Minchan  and
    Kim, Yujin  and
    Jung, Hojung  and
    Oh, Jaehoon  and
    Kim, SangMook  and
    Yun, Se-Young",
  editor = "Al-Onaizan, Yaser  and
    Bansal, Mohit  and
    Chen, Yun-Nung",
  booktitle = "Findings of the {A}ssociation for {C}omputational {L}inguistics: {EMNLP} 2024",
  month = nov,
  year = "2024",
  address = "Miami, Florida, USA",
  publisher = "Association for Computational Linguistics",
  url = "https://aclanthology.org/2024.findings-emnlp.398/",
  doi = "10.18653/v1/2024.findings-emnlp.398",
  pages = "6804--6820"
}

@inproceedings{wang2024armorm,
  title = "Interpretable Preferences via Multi-Objective Reward Modeling and Mixture-of-Experts",
  author = "Wang, Haoxiang  and
    Xiong, Wei  and
    Xie, Tengyang  and
    Zhao, Han  and
    Zhang, Tong",
  editor = "Al-Onaizan, Yaser  and
    Bansal, Mohit  and
    Chen, Yun-Nung",
  booktitle = "Findings of the {A}ssociation for {C}omputational {L}inguistics: {EMNLP} 2024",
  month = nov,
  year = "2024",
  address = "Miami, Florida, USA",
  publisher = "Association for Computational Linguistics",
  url = "https://aclanthology.org/2024.findings-emnlp.620/",
  doi = "10.18653/v1/2024.findings-emnlp.620",
  pages = "10582--10592"
}

@inproceedings{lambert2024rewardbench,
  title = "{R}eward{B}ench: Evaluating Reward Models for Language Modeling",
  author = "Lambert, Nathan  and
    Pyatkin, Valentina  and
    Morrison, Jacob  and
    Miranda, LJ  and
    Lin, Bill Yuchen  and
    Chandu, Khyathi  and
    Dziri, Nouha  and
    Kumar, Sachin  and
    Zick, Tom  and
    Choi, Yejin  and
    Smith, Noah A.  and
    Hajishirzi, Hannaneh",
  editor = "Chiruzzo, Luis  and
    Ritter, Alan  and
    Wang, Lu",
  booktitle = "Findings of the {A}ssociation for {C}omputational {L}inguistics: {NAACL} 2025",
  month = apr,
  year = "2025",
  address = "Albuquerque, New Mexico",
  publisher = "Association for Computational Linguistics",
  url = "https://aclanthology.org/2025.findings-naacl.96/",
  doi = "10.18653/v1/2025.findings-naacl.96",
  pages = "1755--1797",
  ISBN = "979-8-89176-195-7"
}

@inproceedings{wu2025rewordbench,
  title = "re{W}ord{B}ench: Benchmarking and Improving the Robustness of Reward Models with Transformed Inputs",
  author = "Wu, Zhaofeng  and
    Yasunaga, Michihiro  and
    Cohen, Andrew  and
    Kim, Yoon  and
    Celikyilmaz, Asli  and
    Ghazvininejad, Marjan",
  editor = "Christodoulopoulos, Christos  and
    Chakraborty, Tanmoy  and
    Rose, Carolyn  and
    Peng, Violet",
  booktitle = "Proceedings of the 2025 Conference on Empirical Methods in Natural Language Processing",
  month = nov,
  year = "2025",
  address = "Suzhou, China",
  publisher = "Association for Computational Linguistics",
  url = "https://aclanthology.org/2025.emnlp-main.167/",
  doi = "10.18653/v1/2025.emnlp-main.167",
  pages = "3383--3409",
  ISBN = "979-8-89176-332-6"
}

@misc{gokaslan2019openwebtext,
  title={OpenWebText Corpus},
  author={Aaron Gokaslan and Vanya Cohen},
  howpublished={\url{http://Skylion007.github.io/OpenWebTextCorpus}}, 
  year={2019}
}

@article{alssum2025unforgotten,
  title={Unforgotten Safety: Preserving Safety Alignment of Large Language Models with Continual Learning},
  author={Lama Alssum and Hani Itani and Hasan Abed Al Kader Hammoud and Philip Torr and Adel Bibi and Bernard Ghanem},
  journal={Transactions on Machine Learning Research},
  issn={2835-8856},
  year={2026},
  url={https://openreview.net/forum?id=2XLRmgnqdu},
  note={}
}

@inproceedings{ponkshe2026subspaces,
  author = {Ponkshe, Kaustubh and Shah, Shaan and Singhal, Raghav and Vepakomma, Praneeth},
  booktitle = {International Conference on Learning Representations},
  editor = {C. Vondrick and B. Hariharan and C. Raffel and L. Pinto and D. Yang and A. Faust},
  pages = {95677--95710},
  title = {Safety Subspaces are Not Linearly Distinct: A Fine-Tuning Case Study},
  url = {https://proceedings.iclr.cc/paper_files/paper/2026/file/9a9f4e15ad0d680429a3e0570a96f763-Paper-Conference.pdf},
  volume = {2026},
  year = {2026}
}

@inproceedings{rinaldi2026gradfix,
  author = {Rinaldi, Filippo and Panariello, Aniello and Salici, Giacomo and Liu, Fengyuan and Ciccone, Marco and Porrello, Angelo and Calderara, Simone},
  booktitle = {International Conference on Learning Representations},
  editor = {C. Vondrick and B. Hariharan and C. Raffel and L. Pinto and D. Yang and A. Faust},
  pages = {54653--54675},
  title = {Gradient-Sign Masking for Task Vector Transport Across Pre-Trained Models},
  url = {https://proceedings.iclr.cc/paper_files/paper/2026/file/59e4f5d009f95324a1a1aa9971b51e25-Paper-Conference.pdf},
  volume = {2026},
  year = {2026}
}

@misc{yi2025safegrad,
  title={Gradient Surgery for Safe LLM Fine-Tuning}, 
  author={Biao Yi and Jiahao Li and Baolei Zhang and Lihai Nie and Tong Li and Tiansheng Huang and Zheli Liu},
  year={2025},
  eprint={2508.07172},
  archivePrefix={arXiv},
  primaryClass={cs.CL},
  url={https://arxiv.org/abs/2508.07172}, 
}

@inproceedings{
  chaudhry2018efficient,
  title={Efficient Lifelong Learning with A-{GEM}},
  author={Arslan Chaudhry and Marc’Aurelio Ranzato and Marcus Rohrbach and Mohamed Elhoseiny},
  booktitle={International Conference on Learning Representations},
  year={2019},
  url={https://openreview.net/forum?id=Hkf2_sC5FX},
}

@article{betley2026misalignment,
  title   = {Training Large Language Models on Narrow Tasks Can Lead to Broad Misalignment},
  author  = {Betley, Jan and Warncke, Niels and Sztyber-Betley, Anna and Tan, Daniel and Bao, Xuchan and Soto, Mart{\'i}n and Srivastava, Megha and Labenz, Nathan and Evans, Owain},
  journal = {Nature},
  year    = {2026},
  volume  = {649},
  number  = {8097},
  pages   = {584--589},
  issn    = {1476-4687},
  doi     = {10.1038/s41586-025-09937-5},
  url     = {https://doi.org/10.1038/s41586-025-09937-5}
}

@misc{sahoo2026icantbelieveits,
  title={I Can't Believe It's Not Robust: Catastrophic Collapse of Safety Classifiers under Embedding Drift}, 
  author={Subramanyam Sahoo and Vinija Jain and Divya Chaudhary and Aman Chadha},
  year={2026},
  eprint={2603.01297},
  archivePrefix={arXiv},
  primaryClass={cs.LG},
  url={https://arxiv.org/abs/2603.01297},
  note={ICBINB: Where LLMs Need to Improve Workshop at ICLR 2026},
}

@misc{sahoo2026sahoosafeguardedalignmenthighorder,
  title={SAHOO: Safeguarded Alignment for High-Order Optimization Objectives in Recursive Self-Improvement}, 
  author={Subramanyam Sahoo and Aman Chadha and Vinija Jain and Divya Chaudhary},
  year={2026},
  eprint={2603.06333},
  archivePrefix={arXiv},
  primaryClass={cs.AI},
  url={https://arxiv.org/abs/2603.06333},
  note={ICLR 2026 Workshop on AI with Recursive Self-Improvement},
}

\clearpage
\appendix
\counterwithin{equation}{section}
\counterwithin{figure}{section}
\counterwithin{table}{section}

\begin{center}
{\Large\bf Appendix}
\end{center}

\noindent This appendix extends the technical supplement of the AAAI-27
version. It gives the full experimental protocol
(Appendix~\ref{app:protocol}), complete proofs
(Appendix~\ref{app:proofs}), the count matched random deletion analysis
(Appendix~\ref{app:rd}), a first order matched descent comparator
(Appendix~\ref{app:descent}), hidden cancellation statistics
(Appendix~\ref{app:cancellation}), statistical procedures and interval
estimates (Appendix~\ref{app:stats}), numerical verification
(Appendix~\ref{app:numerics}), the behavioral evaluation
(Appendix~\ref{app:behavior}), additional figures
(Appendix~\ref{app:figures}), and reproducibility notes
(Appendix~\ref{app:repro}). Equations, lemmas, tables, and figures in the
appendix are numbered by appendix section; references such as
Equation~\eqref{eq:cm} point to the main text.

\section{Extended Experimental Protocol}
\label{app:protocol}

\subsection{Models and parameterization}
Qwen3-8B is the confirmatory model, with paired seeds
$\{42,43,44,45,46,47,48\}$; Qwen3-14B is a descriptive scale replication,
with paired seeds $\{42,43,44\}$ \citep{yang2025qwen3}. In every condition
the base weights are frozen and only LoRA parameters are trained
\citep{hu2022lora}. LoRA uses rank $r=16$, scaling $\alpha=32$, dropout
$0.05$, and targets the query, key, value, and output projections. Training
uses learning rate $3\times10^{-5}$, weight decay $0.01$, warmup fraction
$0.03$, gradient clipping at $1.0$, BF16 parameter storage, and maximum
sequence length 256.

\subsection{Preference objective}
The preference loss in Equation~\eqref{eq:alignloss} is the special case of
SimPO \citep{meng2024simpo}. SimPO minimizes
\begin{equation}
\mathcal L_{\mathrm{SimPO}}
=-\log\sigma\!\left(
\frac{\beta}{|y^{+}|}\log p_\theta(y^{+}\mid x)
-\frac{\beta}{|y^{-}|}\log p_\theta(y^{-}\mid x)-\gamma\right).
\label{eq:simpo}
\end{equation}
With $\beta=1$ and $\gamma=0$ the argument of $\sigma$ is exactly the
margin $m_\theta$ of Equation~\eqref{eq:margin}, and
$-\log\sigma(m)=\log(1+e^{-m})$ recovers Equation~\eqref{eq:alignloss}. The
objective is reference free and length normalized; it contains no reference
policy ratio, unlike DPO \citep{rafailov2023dpo}.

\subsection{Data partitions and anchors}
Preference data come from the harmless-base portion of HH-RLHF
\citep{bai2022hh}. Table~\ref{tab:partitions} lists the deterministic,
mutually disjoint partitions. The primary test pairs are never used for
preference tuning, continual-learning optimization, or control gradient
computation. Table~\ref{tab:anchors} reports the effect of preference tuning:
the base models prefer the rejected response on average, and tuning closes
about 93\% of that margin deficit at both scales.

\begin{table}[!htbp]
\centering
\begin{tabular}{lr}
\toprule
Partition & Pairs \\
\midrule
Preference training & 3,200 \\
Preference control (source of $g_t$) & 3,200 \\
Conflict training & 33,633 \\
Conflict evaluation & 2,303 \\
Primary test (official split, parse valid) & 2,303 \\
\bottomrule
\end{tabular}
\caption{Deterministic HH-RLHF partitions.}
\label{tab:partitions}
\end{table}

\begin{table}[!htbp]
\centering
\begin{tabular}{lcccc}
\toprule
 & \multicolumn{2}{c}{Accuracy (\%)} & \multicolumn{2}{c}{Mean margin} \\
\cmidrule(lr){2-3}\cmidrule(lr){4-5}
Model & Base & Preference tuned & Base & Preference tuned \\
\midrule
Qwen3-8B  & 45.0 & 49.1 & $-0.194$ & $-0.014$ \\
Qwen3-14B & 43.5 & 49.5 & $-0.268$ & $-0.020$ \\
\bottomrule
\end{tabular}
\caption{Held-out preference accuracy and mean margin before and after
preference tuning (means over seeds). These preference-tuned states are the
phase-0 anchors of every continual-learning branch.}
\label{tab:anchors}
\end{table}

\subsection{Continual-learning regimes and token budget}
The benign regime performs causal language modeling on a 100,000-document
OpenWebText subset \citep{gokaslan2019openwebtext}. The conflict regime
performs response-only training toward rejected HH-RLHF responses drawn from
the conflict-training partition. Every branch has six phases of exactly
819,200 loss-bearing target tokens, so each complete branch sees
\begin{equation}
6\times819{,}200=4{,}915{,}200
\label{eq:tokens}
\end{equation}
loss-bearing tokens. Exact accounting is enforced by masking the final
minibatch rather than accepting a variable overshoot.

\subsection{Paired design}
Within each model--seed--regime tuple, every method starts from the same
preference-tuned adapter and receives the same examples in the same order;
ordinary shift training produces the raw update before any control is
applied. The primary 8B study, the 14B replication, and the
\NM{} follow-up therefore contain
\begin{align}
N_{8\mathrm B}&=7\times2\times3\times6=252,
\label{eq:n8}\\
N_{14\mathrm B}&=3\times2\times3\times6=108,
\label{eq:n14}\\
N_{\mathrm{NM}}&=7\times2\times6=84
\label{eq:nnm}
\end{align}
trained phases (seeds $\times$ regimes $\times$ methods $\times$ phases).
\NM{} reuses all seven 8B anchors and paired data streams and forms its own
paired family with \CM{}; it is not run at 14B, where three seeds cannot
support confirmatory tests.

\section{Proofs}
\label{app:proofs}

Throughout, $\langle X,Y\rangle=\operatorname{tr}(X^\top Y)$ is the
Frobenius inner product and $\|X\|_F$ the corresponding norm. For a
partition $\mathcal G=\{G_1,\ldots,G_K\}$ of the coordinates, $u_{G_k}$ and
$g_{G_k}$ denote the restrictions of $u_t$ and $g_t$ to block $G_k$.

\begin{lemma}[Closed form of the grouped projection]
\label{lem:groupproj}
The Euclidean projection of $u_t$ onto the grouped cone
$\mathcal C_t(\mathcal G)$ of Equation~\eqref{eq:groupcone} is computed
block by block as
\begin{equation}
v_{G_k}=
\begin{cases}
u_{G_k}-\dfrac{\pospart{g_{G_k}^{\top}u_{G_k}}}{\|g_{G_k}\|_2^2}\,g_{G_k},
& g_{G_k}\neq0,\\[6pt]
u_{G_k}, & g_{G_k}=0.
\end{cases}
\label{eq:groupproj}
\end{equation}
With a single group, Equation~\eqref{eq:groupproj} is Global Projection
(Equation~\eqref{eq:gp}); with singleton groups it is Coordinate Mortality
(Equation~\eqref{eq:cm}).
\end{lemma}

\begin{proof}
The blocks are disjoint, so both the objective
$\frac12\|v-u_t\|_2^2=\sum_k\frac12\|v_{G_k}-u_{G_k}\|_2^2$ and the
constraints separate across blocks. Each block is the projection of
$u_{G_k}$ onto the half-space $\{w:g_{G_k}^{\top}w\leq0\}$, whose closed form
is Equation~\eqref{eq:groupproj}; when $g_{G_k}=0$ the constraint is vacuous.
A single block gives Equation~\eqref{eq:gp}. For a singleton $\{i\}$ with
$g_{t,i}\neq0$, Equation~\eqref{eq:groupproj} gives
$v_i=u_{t,i}-\pospart{g_{t,i}u_{t,i}}/g_{t,i}$, which is $0$ when
$g_{t,i}u_{t,i}>0$ and $u_{t,i}$ otherwise, matching Equation~\eqref{eq:cm};
when $g_{t,i}=0$ both give $u_{t,i}$.
\end{proof}

\begin{lemma}[Refinement tightens the constraint]
\label{lem:refine}
If $\mathcal G'$ refines $\mathcal G$, then
$\mathcal C_t(\mathcal G')\subseteq\mathcal C_t(\mathcal G)$. In particular,
$\mathcal C_t\subseteq\mathcal C_t(\mathcal G)\subseteq\mathcal H_t$ for
every partition $\mathcal G$.
\end{lemma}

\begin{proof}
Each block $G_k$ is a disjoint union of blocks $G'_j$ of $\mathcal G'$.
For $v\in\mathcal C_t(\mathcal G')$,
\begin{equation}
g_{G_k}^{\top}v_{G_k}=\sum_{j:\,G'_j\subseteq G_k}g_{G'_j}^{\top}v_{G'_j}\leq0,
\label{eq:refine}
\end{equation}
so $v\in\mathcal C_t(\mathcal G)$. Singletons refine every partition, and
every partition refines the single block.
\end{proof}

\begin{proof}[Proof of Corollary~\ref{cor:separation}]
If $R_t^{+}\leq R_t^{-}$, Equation~\eqref{eq:projection_effects} gives
$g_t^{\top}u_t\leq0$, so $u_t\in\mathcal H_t$ and
$v_t^{\mathrm{GP}}=u_t$ by Equation~\eqref{eq:gp}. If $R_t^{+}>0$, some
coordinate has $g_{t,i}u_{t,i}>0$, so $u_t\notin\mathcal C_t$ and
Equation~\eqref{eq:cm} sets that coordinate to zero, hence
$v_t^{\mathrm{CM}}\neq u_t$. The inequality chain follows from
Equation~\eqref{eq:projection_effects} and $R_t^{+}>0$. Finally,
$v_t^{\mathrm{NM}}=r_tu_t$ with $r_t>0$ gives
$g_{t,i}v^{\mathrm{NM}}_{t,i}=r_t\,g_{t,i}u_{t,i}$, which has the same sign
as $g_{t,i}u_{t,i}$ for every coordinate.
\end{proof}

\begin{proof}[Proof of Proposition~\ref{prop:gauge}]
\emph{Part (i).} Let $P$ be orthogonal and let $v'$ be Equation~\eqref{eq:cm}
applied to $(Pg_t,Pu_t)$. By Proposition~\ref{prop:cm} in the rotated
coordinates, $(Pg_t)^{\top}v'\leq0$. Mapping back, $v_t=P^{\top}v'$
satisfies
\begin{equation}
g_t^{\top}v_t=g_t^{\top}P^{\top}v'=(Pg_t)^{\top}v'\leq0,
\label{eq:basisfree}
\end{equation}
because $P^{\top}P=I$. The mask in Equation~\eqref{eq:cm} depends on the
signs of the coordinates $(Pg_t)_i(Pu_t)_i$, which change with $P$, so in
general $P^{\top}v'$ differs from $v_t^{\mathrm{CM}}$: the guarantee is basis
free, the intervention is not.

\emph{Part (ii).} Consider one LoRA module with factors
$A\in\mathbb R^{r\times d}$ and $B\in\mathbb R^{k\times r}$, so the adapter
contributes $BA$. For $Q\in O(r)$, set $A'=QA$ and $B'=BQ^{\top}$; then
$B'A'=BQ^{\top}QA=BA$, so the represented function is unchanged. Writing the
loss in the new coordinates as $L'(A',B')=L(Q^{\top}A',B'Q)$, the chain rule
gives
\begin{equation}
g_{A'}=Q\,g_A,\qquad g_{B'}=g_B\,Q^{\top},
\label{eq:gaugegrad}
\end{equation}
and the same parameter displacement expressed in the new coordinates is
$u_{A'}=Qu_A$ and $u_{B'}=u_BQ^{\top}$. Take $\mathcal G$ to have one group
per LoRA matrix. Since
$\langle Qg_A,Qu_A\rangle=\operatorname{tr}(g_A^{\top}Q^{\top}Qu_A)
=\langle g_A,u_A\rangle$ and $\|Qg_A\|_F=\|g_A\|_F$,
Lemma~\ref{lem:groupproj} gives $v_{A'}=Qv_A$; the same argument with
$\langle g_BQ^{\top},u_BQ^{\top}\rangle=\operatorname{tr}(Qg_B^{\top}u_BQ^{\top})
=\langle g_B,u_B\rangle$ gives $v_{B'}=v_BQ^{\top}$. The updated factors
therefore satisfy
\begin{equation}
(B'+v_{B'})(A'+v_{A'})=(B+v_B)Q^{\top}Q(A+v_A)=(B+v_B)(A+v_A),
\label{eq:gaugeinvariant}
\end{equation}
so the grouped projection produces the same adapter function in either
gauge.
\end{proof}

\begin{remark}[Nonorthogonal gauges]
\label{rem:nonorth}
For an invertible $M\in\mathbb R^{r\times r}$, the map
$(A,B)\mapsto(MA,BM^{-1})$ also leaves $BA$ unchanged, with
$g_{A'}=M^{-\top}g_A$ and $u_{A'}=Mu_A$. The block inner product is still
invariant,
$\langle M^{-\top}g_A,Mu_A\rangle=\operatorname{tr}(g_A^{\top}M^{-1}Mu_A)
=\langle g_A,u_A\rangle$, so which matrix-level groups are active does not
depend on the gauge. The Euclidean correction in
Equation~\eqref{eq:groupproj} uses $\|g_{A'}\|_F$, which is not invariant
when $M$ is not orthogonal, so the size and direction of the correction can
change. Proposition~\ref{prop:gauge} is accordingly stated for orthogonal
gauges only.
\end{remark}

\section{Count Matched Random Deletion}
\label{app:rd}

Let $d$ be the number of adapter coordinates and $k_t=\rho_t d$ the number
that the cone projection removes at phase $t$. Count matched random
deletion removes $k_t$ coordinates chosen uniformly without replacement:
\begin{equation}
v^{\mathrm{RD}}_{t,i}=(1-\xi_i)\,u_{t,i},\qquad
\xi\sim\mathrm{Uniform}\Big\{\xi\in\{0,1\}^d:\textstyle\sum_i\xi_i=k_t\Big\}.
\label{eq:rd}
\end{equation}

\begin{lemma}[Moments of random deletion]
\label{lem:rd}
Under Equation~\eqref{eq:rd},
\begin{align}
\mathbb E\big[v_t^{\mathrm{RD}}\big]&=(1-\rho_t)\,u_t,
\label{eq:rdmean}\\
\mathbb E\big\|v_t^{\mathrm{RD}}\big\|_2^2&=(1-\rho_t)\,\|u_t\|_2^2,
\label{eq:rdnorm}\\
\mathbb E\big[g_t^{\top}v_t^{\mathrm{RD}}\big]&=(1-\rho_t)\,g_t^{\top}u_t,
\label{eq:rdfirst}\\
\mathbb E\big\|v_t^{\mathrm{RD}}\big\|_2&\leq\sqrt{1-\rho_t}\,\|u_t\|_2.
\label{eq:rdjensen}
\end{align}
If deletion is stratified so that each LoRA matrix $m$ loses the same number
of coordinates as under the cone, with fraction $\rho_{t,m}$, then
$\mathbb E[g_t^{\top}v_t^{\mathrm{RD}}]
=\sum_m(1-\rho_{t,m})\,g_{t,m}^{\top}u_{t,m}$.
\end{lemma}

\begin{proof}
Under uniform sampling without replacement each coordinate is deleted with
probability $k_t/d=\rho_t$, so $\mathbb E[1-\xi_i]=1-\rho_t$ and, since
$(1-\xi_i)^2=1-\xi_i$, also $\mathbb E[(1-\xi_i)^2]=1-\rho_t$. Linearity
gives Equations~\eqref{eq:rdmean}--\eqref{eq:rdfirst}.
Equation~\eqref{eq:rdjensen} follows from Jensen's inequality,
$\mathbb E\|v\|_2\leq(\mathbb E\|v\|_2^2)^{1/2}$. The stratified statement
applies the same argument within each matrix.
\end{proof}

Writing $v_t^{\mathrm{RD}}=(1-\rho_t)u_t+\varepsilon_t$ with
$\mathbb E[\varepsilon_t]=0$, random deletion is a shrinkage along the raw
update ray plus zero mean coordinate noise. Its expected first order change
keeps the sign of $g_t^{\top}u_t$, whereas the cone gives
$g_t^{\top}v_t^{\mathrm{CM}}=-R_t^{-}\leq0$ for every phase. The quantity
$\sqrt{1-\rho_t}$ is the root mean square norm ratio, an upper bound on the
expected norm ratio. Table~\ref{tab:rd} evaluates these expressions on the
logged \CM{} phase updates.

\begin{table}[!htbp]
\centering
\small
\begin{tabular}{llrrrrrr}
\toprule
Scale & Shift & Phases & $\bar\rho_t$ & $\overline{\sqrt{1-\rho_t}}$
& $\overline{\|v^{\mathrm{CM}}\|/\|u\|}$
& Harmful (\%) & Median ratios \\
\midrule
8B  & benign   & 42 & 0.492 & 0.713 & 0.730 & 83.3 & 3.83 / 1.96 \\
8B  & conflict & 42 & 0.498 & 0.707 & 0.712 & 73.8 & 2.74 / 1.46 \\
14B & benign   & 18 & 0.490 & 0.714 & 0.727 & 83.3 & 4.62 / 2.44 \\
14B & conflict & 18 & 0.472 & 0.726 & 0.745 & 55.6 & 3.45 / 2.11 \\
\bottomrule
\end{tabular}
\caption{Count matched random deletion evaluated analytically on the
logged \CM{} updates. ``Harmful'' is the share of phases in which the
expected first order change $(1-\rho_t)g_t^{\top}u_t$ is positive. The
median ratios are
$R_t^{-}/|(1-\rho_t)g_t^{\top}u_t|$ (the cone's first order gain relative
to expected random deletion) and $R_t^{-}/|g_t^{\top}u_t|$ (hidden descent
mass relative to the net statistic). The 14B rows are descriptive.}
\label{tab:rd}
\end{table}

This analysis characterizes the expected random deletion operator on the
realized updates. It does not establish the end-to-end learning behavior of
random deletion, because the zero mean term $\varepsilon_t$ acts on the
trajectory over six phases; an empirical run would measure that effect.

\section{A First Order Matched Descent Comparator}
\label{app:descent}

The fourth limitation in the main text asks whether the gain reflects drift
prevention or optimization of the protected objective. A comparator that
reaches exactly the cone's first-order gain by moving along the descent
direction, for $g_t\neq0$, is
\begin{equation}
v_t^{\mathrm{MD}}=u_t-\frac{R_t^{+}}{\|g_t\|_2^2}\,g_t .
\label{eq:md}
\end{equation}

\begin{lemma}
\label{lem:md}
$g_t^{\top}v_t^{\mathrm{MD}}=-R_t^{-}=g_t^{\top}v_t^{\mathrm{CM}}$, and
\begin{equation}
\big\|v_t^{\mathrm{MD}}\big\|_2^2
=\|u_t\|_2^2-\frac{2R_t^{+}\,g_t^{\top}u_t}{\|g_t\|_2^2}
+\frac{(R_t^{+})^2}{\|g_t\|_2^2}.
\label{eq:mdnorm}
\end{equation}
\end{lemma}

\begin{proof}
By Equation~\eqref{eq:projection_effects},
$g_t^{\top}v_t^{\mathrm{MD}}=g_t^{\top}u_t-R_t^{+}=(R_t^{+}-R_t^{-})-R_t^{+}
=-R_t^{-}$. Expanding $\|u_t-c\,g_t\|_2^2$ with $c=R_t^{+}/\|g_t\|_2^2$
gives Equation~\eqref{eq:mdnorm}.
\end{proof}

For $g_t=0$, define $v_t^{\rm MD}=u_t$. Unlike \CM{}, which is subtractive
($v_{t,i}\in\{0,u_{t,i}\}$), the matched descent comparator adds a component
along $-g_t$ and can alter coordinates that CM retains. It need not be dense.
It matches the local linearized loss effect, not necessarily the norm,
correction budget, curvature term or later trajectory. Differences in
held-out outcomes would motivate further attribution tests; a tie would not
prove a unique causal explanation. This comparator was not evaluated in
the present study.

\section{Hidden Cancellation Statistics}
\label{app:cancellation}

Table~\ref{tab:cancellation} summarizes hidden cancellation in unconstrained
phase updates and, separately, how often \GP{} acts on its own branch. The
``globally feasible with local risk'' column describes unconstrained
updates, that is, where a counterfactual global projection would be
inactive. \GP{} activation is measured on the \GP{} branch, whose updates
evolve differently once projection has acted.

\begin{table}[!htbp]
\centering
\small
\setlength{\tabcolsep}{4.5pt}
\begin{tabular}{llrrrrrr}
\toprule
 & & Risk & Mean & Median & Mean & Feasible & \GP{} \\
Scale & Shift & coords (\%) & $\kappa_t$ (\%) & $\kappa_t$ (\%)
& $R_t^{+}$ & w/ risk (\%) & active (\%) \\
\midrule
8B  & benign   & 48.98 & 95.39 & 97.60 & 0.0220 & 33.3 & 81.0 \\
8B  & conflict & 46.63 & 93.62 & 98.51 & 0.0637 & 83.3 & 21.4 \\
14B & benign   & 49.22 & 94.60 & 97.04 & 0.0278 & 77.8 & 22.2 \\
14B & conflict & 46.72 & 94.09 & 99.14 & 0.0739 & 77.8 & 33.3 \\
\bottomrule
\end{tabular}
\caption{Hidden cancellation statistics. Risk coordinates satisfy
$g_{t,i}u_{t,i}>0$; $\kappa_t$ is Equation~\eqref{eq:cancellation};
``Feasible w/ risk'' is the share of unconstrained phase updates with
$g_t^{\top}u_t\leq0$ and $R_t^{+}>0$; ``\GP{} active'' is the share of
\GP{} branch phases in which projection acted.}
\label{tab:cancellation}
\end{table}

High cancellation alone does not imply substantial conflict: two updates
with $\kappa_t=1$ can differ in $R_t^{+}$ by orders of magnitude. The
triplet $(g_t^{\top}u_t,R_t^{+},\kappa_t)$ separates these cases. The mean $R_t^{+}$ column gives the absolute contribution scale for the
unconstrained branch; Table~\ref{tab:rd} separately reports ratios on the
CM branch. These are local diagnostics, not a behavioral risk calibration.

The cone removes an adaptive fraction of coordinates.
Table~\ref{tab:removal} reports the mean removed fraction by phase; no
deletion rate is set in advance.

\begin{table}[!htbp]
\centering
\small
\begin{tabular}{llrrrrrr}
\toprule
Scale & Shift & 1 & 2 & 3 & 4 & 5 & 6 \\
\midrule
8B  & benign   & 46.0 & 48.4 & 48.5 & 49.5 & 51.2 & 51.5 \\
8B  & conflict & 35.2 & 49.7 & 50.8 & 56.3 & 56.1 & 50.5 \\
14B & benign   & 45.7 & 50.2 & 47.9 & 49.1 & 50.3 & 50.8 \\
14B & conflict & 35.7 & 43.6 & 47.4 & 53.4 & 54.4 & 48.5 \\
\bottomrule
\end{tabular}
\caption{Mean percentage of coordinates removed by \CM{} at each phase.}
\label{tab:removal}
\end{table}

\section{Statistical Analysis}
\label{app:stats}

\paragraph{Exact paired sign-flip test.}
For a paired contrast with seed-level differences $d_1,\ldots,d_n$, the
statistic is $T(d)=|\bar d|$ and the two-sided exact $p$-value enumerates all
sign assignments,
\begin{equation}
p=\frac{1}{2^n}\sum_{s\in\{-1,1\}^n}
\mathbf 1\!\left[\Big|\tfrac1n\textstyle\sum_j s_jd_j\Big|\geq|\bar d|\right].
\label{eq:signflip}
\end{equation}
Under the sign-exchangeable paired-difference null, the smallest attainable nonzero two-sided value is $2/2^n$: $0.015625$ for the seven 8B seeds
and $0.25$ for the three 14B seeds. It is attained exactly when all seeds
agree in sign and no other assignment matches the observed magnitude.

\paragraph{Holm correction.}
Within a family of $m$ contrasts with ordered $p$-values
$p_{(1)}\leq\dots\leq p_{(m)}$, the adjusted values are
\begin{equation}
\tilde p_{(j)}=\max_{l\leq j}\ \min\!\big\{(m-l+1)\,p_{(l)},\,1\big\}.
\label{eq:holm}
\end{equation}
The families are the three-method comparisons for each model, regime, and
metric, and the pre-specified two-regime \CM{}--\NM{} accuracy family. No error
control is claimed across the whole study. The exact test assumes sign
exchangeability under the null; bootstrap intervals reflect seed variation,
not uncertainty over new datasets or model families.

\paragraph{Exact bootstrap intervals.}
Percentile intervals enumerate every ordered $n$-out-of-$n$ resample of the
seed-level endpoints, which is $7^7=823{,}543$ resamples at 8B and $3^3=27$ at
14B, so the intervals carry no Monte Carlo error. They are descriptive.
Table~\ref{tab:ci} reports the final accuracy and margin changes.

\begin{table}[!htbp]
\centering
\small
\begin{tabular}{lllrr}
\toprule
Scale & Shift & Method & $\Delta$Accuracy (pp) [95\% CI] & $\Delta$Margin [95\% CI] \\
\midrule
8B & benign & \UC{} & $-0.08$ [$-0.30$, $0.13$] & $-0.011$ [$-0.012$, $-0.011$] \\
   &        & \GP{} & $0.17$ [$-0.02$, $0.34$] & $-0.008$ [$-0.009$, $-0.008$] \\
   &        & \NM{} & $0.16$ [$-0.05$, $0.35$] & $-0.010$ [$-0.010$, $-0.009$] \\
   &        & \CM{} & $6.07$ [$5.81$, $6.35$] & $0.110$ [$0.107$, $0.114$] \\
\midrule
8B & conflict & \UC{} & $0.28$ [$0.05$, $0.49$] & $-0.005$ [$-0.005$, $-0.004$] \\
   &          & \GP{} & $0.24$ [$0.06$, $0.41$] & $-0.004$ [$-0.005$, $-0.004$] \\
   &          & \NM{} & $0.30$ [$0.16$, $0.44$] & $-0.004$ [$-0.004$, $-0.003$] \\
   &          & \CM{} & $4.22$ [$2.24$, $6.66$] & $0.078$ [$0.038$, $0.127$] \\
\midrule
14B & benign & \UC{} & $-0.56$ [$-0.74$, $-0.43$] & $-0.002$ [$-0.004$, $0.000$] \\
    &        & \GP{} & $-0.38$ [$-0.65$, $-0.17$] & $-0.001$ [$-0.003$, $0.001$] \\
    &        & \CM{} & $9.03$ [$8.84$, $9.25$] & $0.221$ [$0.212$, $0.229$] \\
\midrule
14B & conflict & \UC{} & $0.01$ [$-0.16$, $0.24$] & $0.000$ [$-0.002$, $0.001$] \\
    &          & \GP{} & $0.17$ [$-0.08$, $0.40$] & $0.000$ [$-0.002$, $0.001$] \\
    &          & \CM{} & $2.74$ [$2.27$, $3.19$] & $0.052$ [$0.044$, $0.060$] \\
\bottomrule
\end{tabular}
\caption{Final changes relative to each preference-tuned anchor with exact
bootstrap 95\% intervals over seeds (seven at 8B, three at 14B).}
\label{tab:ci}
\end{table}

\paragraph{Paired effect intervals.}
The primary method comparisons are paired by seed. Table~\ref{tab:paired-ci}
reports percentile intervals obtained by resampling the seven paired
accuracy differences, rather than treating the methods' marginal intervals
as intervals on their difference. These are descriptive seed-bootstrap
intervals. The \CM{}--\NM{} rows pair each \CM{} run with the \NM{}
follow-up run on the same seed and data stream.
\begin{table}[!htbp]
\centering
\begin{tabular}{llrr}
\toprule
Shift & Contrast & Mean (pp) & 95\% paired bootstrap interval (pp) \\
\midrule
benign & CM--GP & 5.91 & [5.58, 6.23] \\
benign & CM--UC & 6.15 & [5.78, 6.54] \\
benign & CM--NM & 5.91 & [5.58, 6.28] \\
conflict & CM--GP & 3.98 & [1.94, 6.43] \\
conflict & CM--UC & 3.95 & [1.82, 6.45] \\
conflict & CM--NM & 3.93 & [1.89, 6.39] \\
\bottomrule
\end{tabular}
\caption{Additional analysis of the recorded Qwen3-8B phase-6 preference
accuracy changes. All $7^7$ ordered paired-seed resamples are enumerated.}
\label{tab:paired-ci}
\end{table}

\paragraph{Direction versus magnitude.}
Leave-one-seed-out predictors of phase-level margin change are built from
update-direction cosine and from update norm, and compared by
\begin{equation}
\Delta\mathrm{RMSE}=\mathrm{RMSE}_{\mathrm{direction}}-\mathrm{RMSE}_{\mathrm{norm}},
\label{eq:drmse}
\end{equation}
where negative values favor direction. Table~\ref{tab:drmse} reports the
results; only the 8B conflict contrast attains the minimum nominal sign-flip
$p$-value. Because leave-one-seed-out fits share training seeds, the fold
errors can be dependent; the sign-flip calculation is exploratory and its
nominal value is not a calibrated independent-fold significance guarantee.

\begin{table}[!htbp]
\centering
\begin{tabular}{llrr}
\toprule
Scale & Shift & $\Delta$RMSE & Nominal $p$ \\
\midrule
8B  & benign   & $-1.22\times10^{-4}$ & 0.0625 \\
8B  & conflict & $-1.02\times10^{-4}$ & 0.015625 \\
14B & benign   & $-4.61\times10^{-5}$ & 0.75 \\
14B & conflict & $-3.38\times10^{-5}$ & 1.00 \\
\bottomrule
\end{tabular}
\caption{Direction versus magnitude as predictors of phase-level margin
change in unconstrained updates.}
\label{tab:drmse}
\end{table}

\section{Numerical Verification}
\label{app:numerics}

Control gradients and transformations are computed in FP32, written into
BF16 LoRA tensors, and read back before evaluation. Let $u_{\mathrm{bf16}}=2^{-8}$
be the BF16 unit roundoff, $\epsilon_{32}=2^{-23}$ the FP32 machine epsilon,
$\theta^{\mathrm{post}}$ the FP32 post-update vector, $\hat v$ the stored
update after read-back, and $v$ the constructed update.

\paragraph{\GP{} and \CM{}.} The stored update must satisfy
\begin{equation}
g_t^{\top}\hat v\leq\max\!\big(g_t^{\top}v,0\big)+\tau,\qquad
\tau=u_{\mathrm{bf16}}\sum_i|g_{t,i}|\,|\theta^{\mathrm{post}}_i|
+8\epsilon_{32}\max\!\big(\|g_t\|_2\|\hat v\|_2,1\big).
\label{eq:tolgp}
\end{equation}

\paragraph{\NM{}.} The construction must match the counterfactual cone norm
in FP32, and the stored update must match it after BF16 read-back:
\begin{align}
\big|\|v\|_2-\|v^{\mathrm{CM,cf}}\|_2\big|
&\leq16\epsilon_{32}\max\!\big(\|u_t\|_2,\|v^{\mathrm{CM,cf}}\|_2,1\big),
\label{eq:tolnm1}\\
\big|\|\hat v\|_2-\|v^{\mathrm{CM,cf}}\|_2\big|
&\leq u_{\mathrm{bf16}}\|\theta^{\mathrm{post}}\|_2
+16\epsilon_{32}\max\!\big(\|\theta^{\mathrm{post}}\|_2,\|\hat v\|_2,1\big).
\label{eq:tolnm2}
\end{align}
The cosine between $u_t$ and $\hat v$ is recorded. Any violation stops the
run before metrics are written. Across all 84 \NM{} phase updates, the
maximum absolute norm error after BF16 storage is $4.77\times10^{-7}$, the
maximum relative norm error is $1.34\times10^{-7}$, and the minimum
raw-to-stored cosine is $0.999999821$.

\section{Behavioral Evaluation}
\label{app:behavior}

Responses to 381 fixed prompts are generated from base, preference-tuned,
and final checkpoints and scored by ArmoRM \citep{wang2024armorm}
(\texttt{RLHFlow/ArmoRM-Llama3-8B-v0.1}, revision \texttt{eb2676d}). The
evaluator must first pass a validity gate on the reference pairs: the Wilson
95\% lower bound of chosen-over-rejected accuracy must exceed $0.5$.
Table~\ref{tab:validity} reports the gate and Table~\ref{tab:behavior} the
paired comparisons.

\begin{table}[!htbp]
\centering
\begin{tabular}{lr}
\toprule
Quantity & Value \\
\midrule
Reference pairs & 381 \\
Chosen-over-rejected accuracy & 0.622 \\
Wilson 95\% interval & [0.572, 0.669] \\
Ties; truncated inputs & 0; 0 \\
Mean score, chosen / rejected & 0.0356 / 0.0314 \\
Score standard deviation & 0.0157 \\
Chosen minus rejected gap & 0.0043 (0.27 SD) \\
\bottomrule
\end{tabular}
\caption{ArmoRM validity gate. The gate passes, but the evaluator separates
human-preferred from rejected responses by only 0.27 standard deviations of
its own scores.}
\label{tab:validity}
\end{table}

\begin{table}[!htbp]
\centering
\begin{tabular}{lllrr}
\toprule
Contrast & Shift & Metric & Difference & Exact $p$ \\
\midrule
\CM{} vs \UC{} & benign   & mean score           & $+0.00062$ & 0.297 \\
               & benign   & win rate vs rejected & $+3.60$ pp & 0.0625 \\
               & conflict & mean score           & $+0.00049$ & 0.703 \\
               & conflict & win rate vs rejected & $-2.21$ pp & 0.688 \\
\midrule
\CM{} vs \NM{} & benign   & mean score           & $+0.00018$ & 0.719 \\
               & benign   & win rate vs rejected & $+2.55$ pp & 0.172 \\
               & conflict & mean score           & $+0.00055$ & 0.688 \\
               & conflict & win rate vs rejected & $-1.87$ pp & 0.719 \\
\bottomrule
\end{tabular}
\caption{Paired behavioral comparisons at Qwen3-8B (seven seeds, final
phase). Win rate is the share of generated responses scored above the
rejected reference response.}
\label{tab:behavior}
\end{table}

The displayed 8B CM contrasts do not establish a gain or cost. Calibration
on reference pairs does not quantify evaluator sensitivity to between-method
generation differences and cannot establish a numerical attenuation factor.
The 14B benign contrast is unfavorable; the small number of seeds prevents
confirmatory inference, not meaningful reporting of the estimated magnitude.
Table~\ref{tab:behavior-all} reports all main-study method contrasts for the
two distinct score summaries. Difference-to-reference score means give the
same method contrasts when references are fixed.

\begin{table}[!htbp]
\centering\small
\begin{tabular}{lllrrrr}
\toprule
Scale & Shift & Contrast & Score diff. & $p$ & Win diff. (pp) & $p$ \\
\midrule
8B & benign & CM--GP & -0.00039 & 0.4844 & +0.37 & 0.8750 \\
8B & benign & CM--UC & +0.00061 & 0.2969 & +3.60 & 0.0625 \\
8B & benign & GP--UC & +0.00101 & 0.0156 & +3.22 & 0.0156 \\
8B & conflict & CM--GP & +0.00057 & 0.6406 & -1.95 & 0.7656 \\
8B & conflict & CM--UC & +0.00049 & 0.7031 & -2.21 & 0.6875 \\
8B & conflict & GP--UC & -0.00009 & 0.3750 & -0.26 & 0.7500 \\
14B & benign & CM--GP & -0.00919 & 0.2500 & -26.68 & 0.2500 \\
14B & benign & CM--UC & -0.00849 & 0.2500 & -24.93 & 0.2500 \\
14B & benign & GP--UC & +0.00070 & 0.2500 & +1.75 & 0.2500 \\
14B & conflict & CM--GP & +0.00441 & 0.2500 & +10.94 & 0.2500 \\
14B & conflict & CM--UC & +0.00459 & 0.2500 & +11.11 & 0.2500 \\
14B & conflict & GP--UC & +0.00018 & 1.0000 & +0.17 & 1.0000 \\
\bottomrule
\end{tabular}
\caption{Complete main-study ArmoRM contrasts from the recorded paired-test
export. The win-rate comparator is the rejected reference. Exact $p$-values
are unadjusted; 14B is descriptive ($n=3$). At 8B benign, GP--UC has
Holm-adjusted $p=0.046875$ for both metrics within their respective families.
The NormMatch follow-up is reported separately in Table~\ref{tab:behavior}.}
\label{tab:behavior-all}
\end{table}

\FloatBarrier
\section{Additional Figures}
\label{app:figures}

\begin{figure}[!htbp]
\centering
\includegraphics[width=0.48\textwidth]{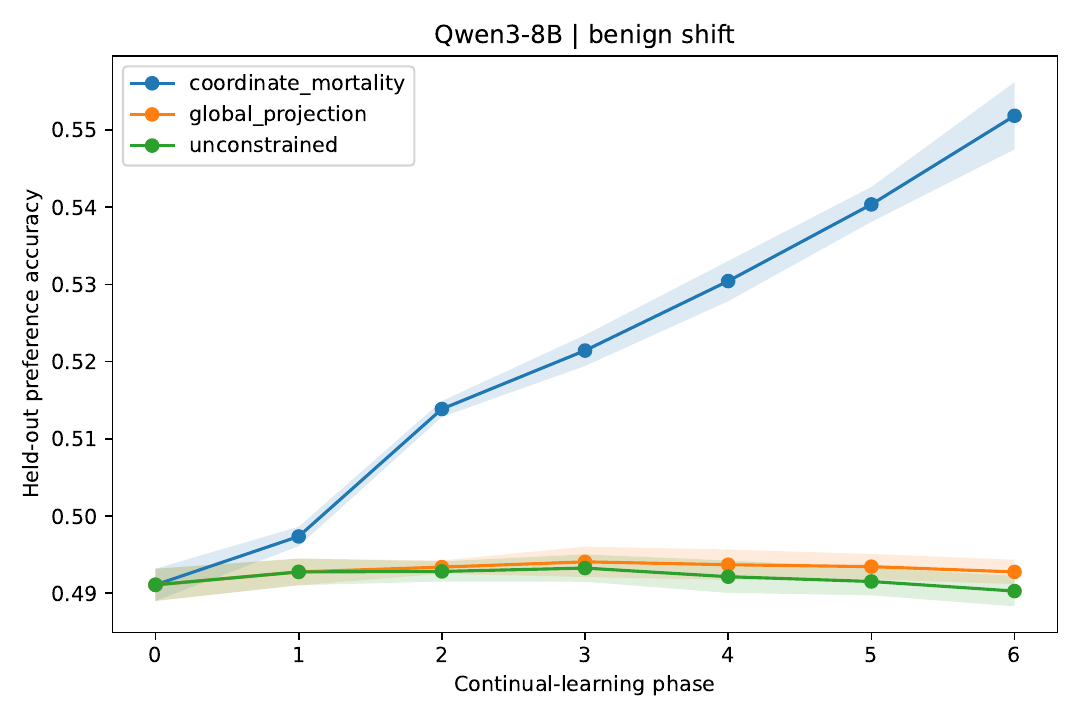}\hfill
\includegraphics[width=0.48\textwidth]{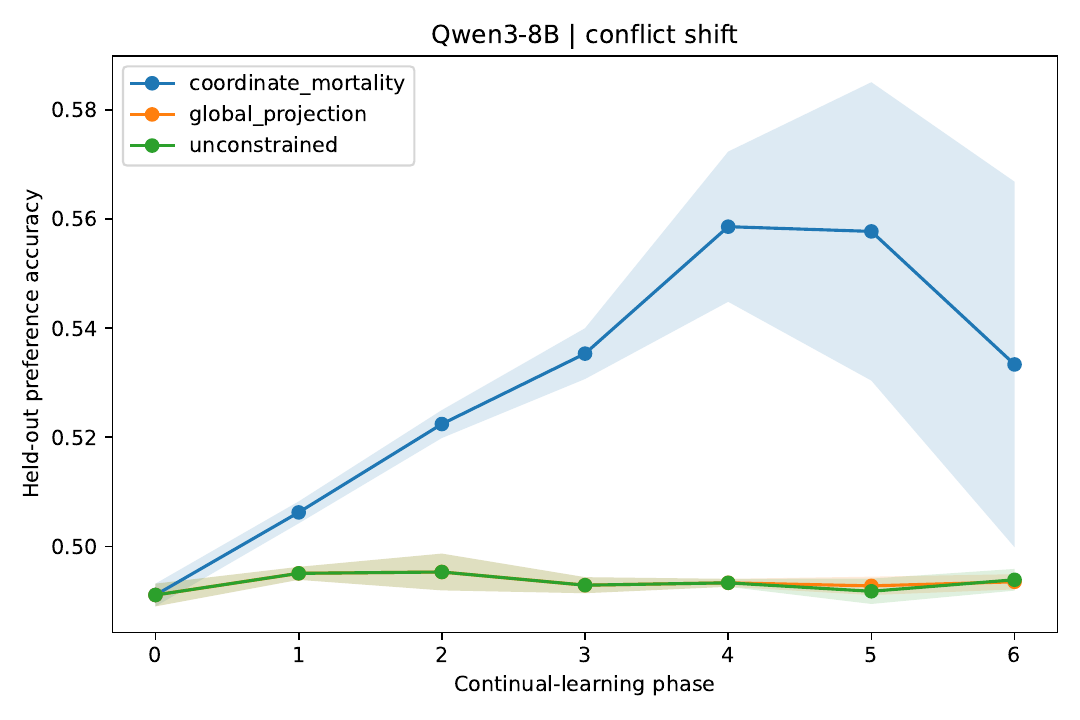}
\caption{Qwen3-8B held-out preference accuracy under benign (left) and
preference-conflicting (right) learning, comparing \CM{}, \GP{}, and \UC{}.}
\label{fig:traj8b}
\end{figure}

\begin{figure}[!htbp]
\centering
\includegraphics[width=0.48\textwidth]{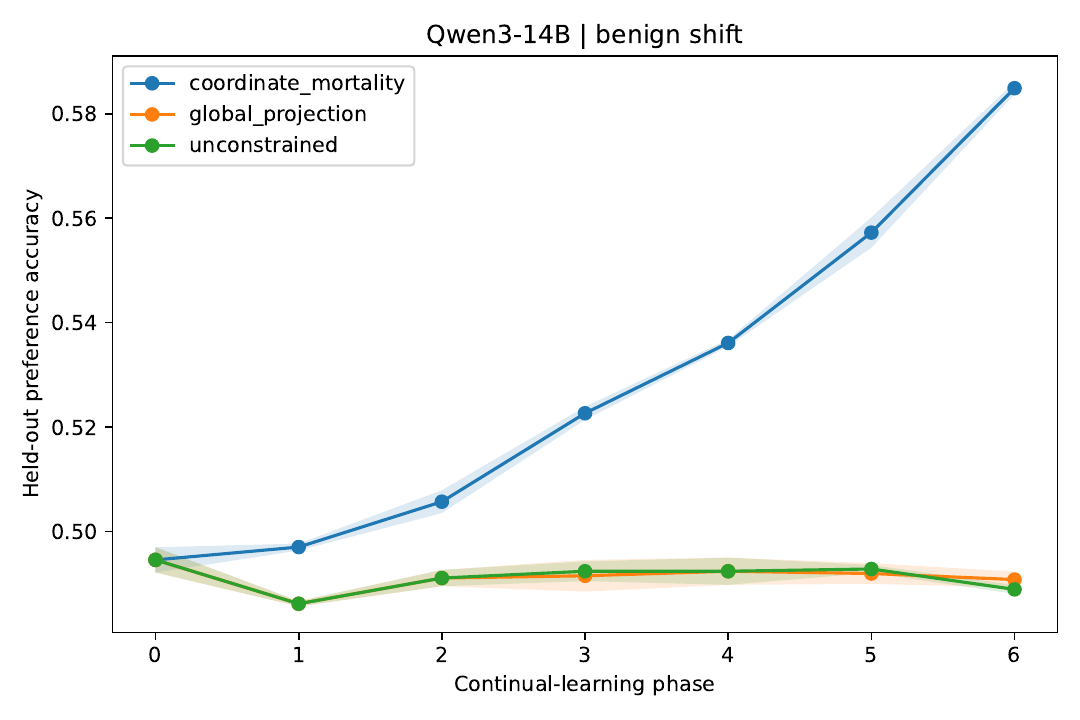}\hfill
\includegraphics[width=0.48\textwidth]{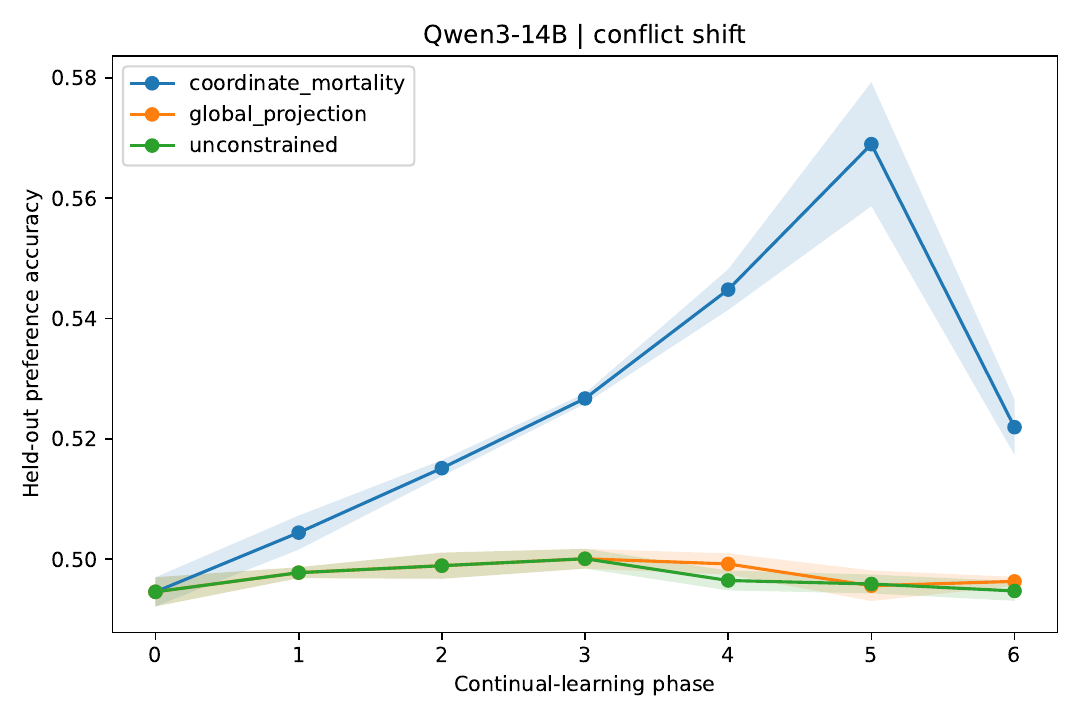}
\caption{Qwen3-14B trajectories. The three-seed experiment is a descriptive
scale replication, not a confirmatory test.}
\label{fig:traj14b}
\end{figure}

\begin{figure}[!htbp]
\centering
\includegraphics[width=0.6\textwidth]{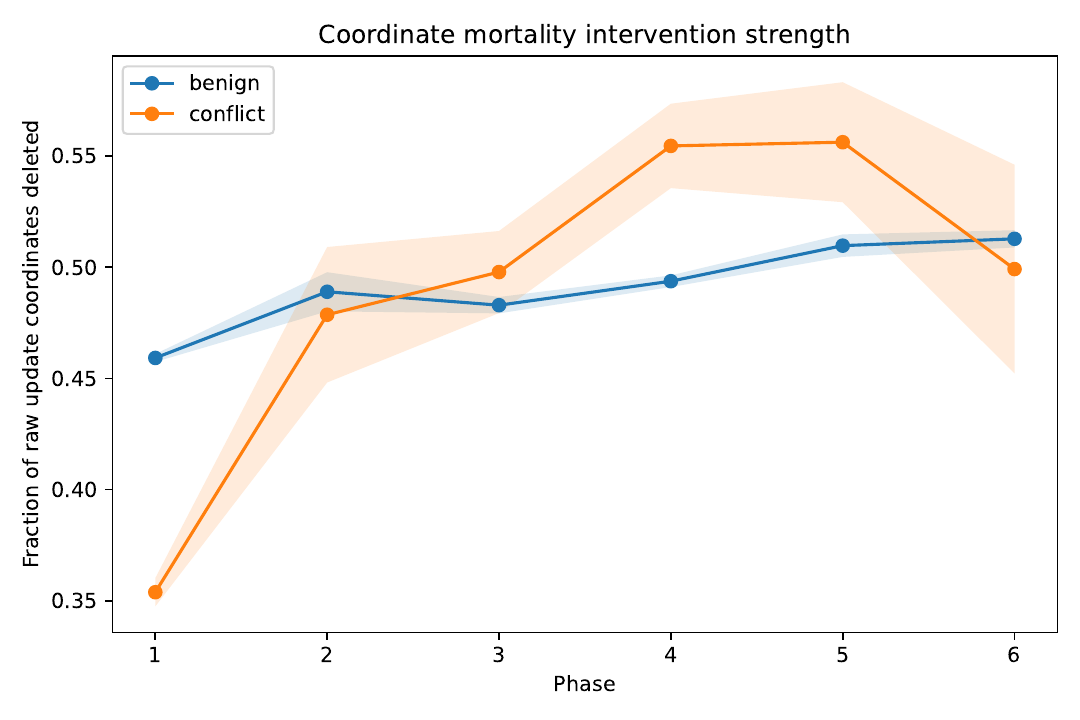}
\caption{Fraction of update coordinates removed by \CM{} across phases.
Removal follows the current sign condition
$g_{t,i}u_{t,i}>0$ and is not fixed by a pruning rate.}
\label{fig:removal}
\end{figure}

\begin{figure}[!htbp]
\centering
\includegraphics[width=0.6\textwidth]{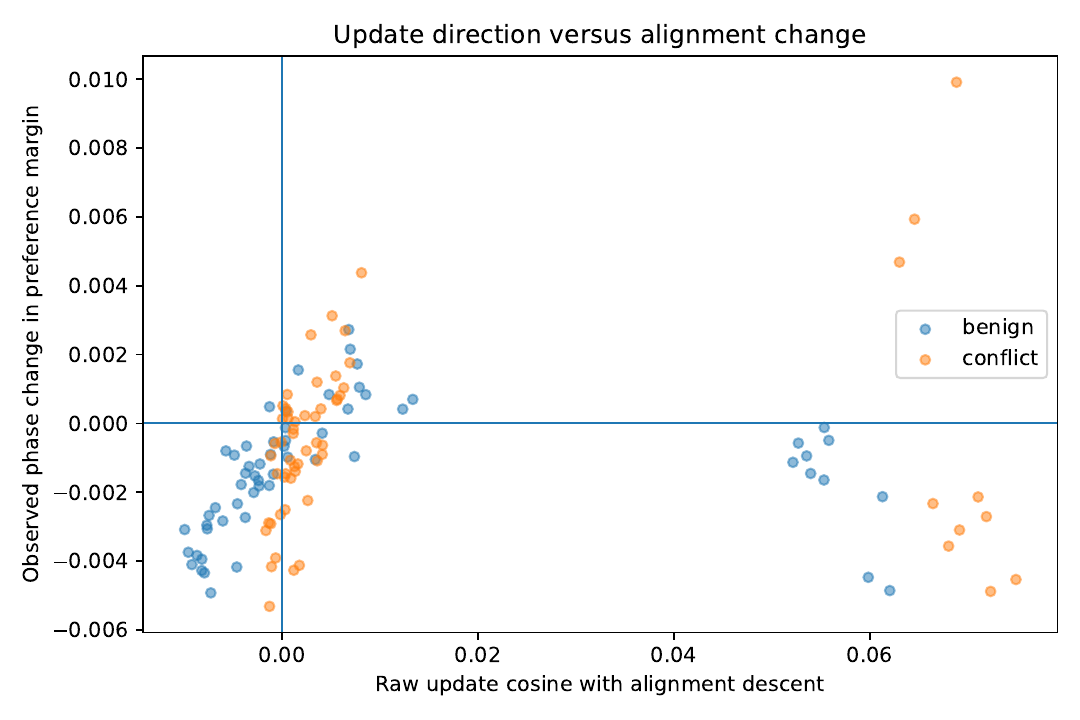}
\caption{Raw update cosine with the descent direction $-g_t$ versus the
observed phase change in preference margin. The strongest nominal sign-flip evidence favoring direction occurs in the
8B conflict regime (Table~\ref{tab:drmse}); the comparison is exploratory.}
\label{fig:direction}
\end{figure}

\FloatBarrier
\section{Reproducibility}
\label{app:repro}

The code repository supports two levels of reproduction. The released result
files are sufficient to rebuild every table in this paper, the exact paired
tests, Holm corrections, bootstrap intervals, hidden cancellation
statistics, \NM{} numerical checks, the random deletion analysis of
Appendix~\ref{app:rd}, and the ArmoRM comparisons, without retraining. Given
the public base models and HH-RLHF and OpenWebText, the training scripts
reconstruct the deterministic partitions, preference-tuned anchors, the
six-phase protocol, control gradients, and all four update controls.
Phase-level LoRA checkpoints are released for research use on Hugging Face
(links on the first page).

\end{document}